\documentclass[10pt,twocolumn]{article}

\usepackage[T1]{fontenc}
\usepackage{microtype}
\usepackage{graphicx}
\usepackage{subcaption}
\usepackage{booktabs}
\usepackage{multirow}
\usepackage{placeins}
\usepackage{xcolor}
\usepackage[hyperfootnotes=false]{hyperref}

\usepackage{preprint}
\usepackage{amsmath}
\usepackage{amssymb}
\usepackage{mathtools}
\usepackage{amsthm}
\usepackage{bm}
\usepackage[capitalize,noabbrev]{cleveref}

\theoremstyle{plain}

\theoremstyle{definition}

\theoremstyle{remark}

\hypersetup{
  pdftitle={More Tasks, Less Signal: Generalizing Interaction Feedback for Success Tracking in Adaptive Curricula},
  pdfauthor={Chao Tang, Lijun Liu, Kaihua Tang, Donghua Zhao, Xian-Sheng Hua},
  pdfsubject={Preprint},
  pdfkeywords={Reinforcement Learning, Curriculum Learning, Success Estimation, Robot Control}
}

\newcommand{\method}{GIST}

\newcommand{\TaskPool}{\mathcal{C}}

\newcommand{\nTasks}{N}
\newcommand{\task}{c}

\newcommand{\taskfeat}{x(\task)}
\newcommand{\featdim}{d}

\newcommand{\upd}{u}

\newcommand{\totalupd}{U}

\newcommand{\Replay}{\mathcal{R}_{\upd}}

\newcommand{\recency}{\tau}

\newcommand{\nEns}{M}

\newcommand{\ptarget}{q}
\newcommand{\conc}{\kappa}
\newcommand{\temp}{T}
\newcommand{\eps}{\varepsilon}

\newcommand{\SampleDist}{\rho_{\upd}}

\runningtitle{More Tasks, Less Signal: Generalizing Interaction Feedback for Success Tracking}

\begin{document}

\twocolumn[
  \preprinttitle{More Tasks, Less Signal: Generalizing Interaction Feedback\\for Success Tracking in Adaptive Curricula}

  \preprintauthors{%
    Chao Tang\textsuperscript{1}\quad
    Lijun Liu\textsuperscript{1}\quad
    Kaihua Tang\textsuperscript{1}\quad
    Donghua Zhao\textsuperscript{1$\dagger$}\quad
    Xian-Sheng Hua\textsuperscript{1}%
  }

  \vskip 0.28in
]

\printpreprintnotice{\textsuperscript{1}Tongji University, Shanghai, China. \textsuperscript{$\dagger$}Corresponding author.\\[2pt]
  \makebox[6.3em][l]{\textbf{GitHub}}\href{https://github.com/chao142857/GIST}{\texttt{https://github.com/chao142857/GIST}}\\
  \makebox[6.3em][l]{\textbf{Project page}}\href{https://gist-rl.github.io/}{\texttt{https://gist-rl.github.io/}}%
}

\begin{abstract}
Success-guided curricula, which concentrate training on tasks near a target success rate, are a simple and effective way to scale robot reinforcement learning to large task pools. We find that per-task tracking can break down as the pool grows: as a nut-threading pool grows from $32$K to $4$M configurations under a fixed budget, a per-task success-guided sampler falls from $34\%$ to $2\%$ held-out success. Per-task estimates leave the curriculum's map of competence blank for unvisited tasks and stale for early failures. The latter can lead to self-reinforcing \emph{stale-zero lock-in}. We introduce \method{} (Generalizing Interaction Feedback for Success Tracking), a descriptor-based estimator that tracks success as a function over the task space from terminated-episode outcomes. Across $737$K frozen-policy rollouts, \method{} maintains low error from $32$K to $4$M configurations and ranks locked tasks by solvability using the per-task sampler's counts and task descriptors. Across locomotion, dexterous manipulation, and nut threading, \method{} improves held-out success, with larger mean gains on larger nut-threading pools.
\end{abstract}

\section{Introduction}
\label{sec:intro}

\begin{figure*}[t]
  \centering
  \includegraphics[width=\textwidth]{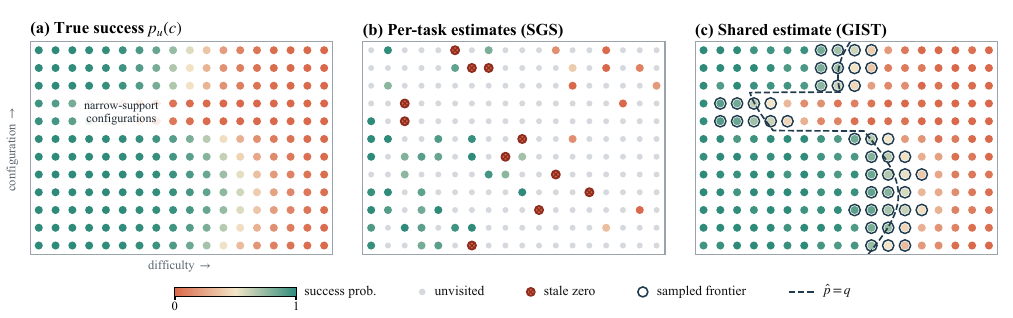}
  \vskip -0.05in
  \caption{\textbf{A curriculum is only as good as its map of competence.} Illustration on a two-dimensional slice of a task space (synthetic values). \textbf{(a)} The current policy's success probability changes smoothly with difficulty but abruptly on narrow-support configurations. \textbf{(b)} A per-task map, as in SGS, is \emph{blank} for unvisited tasks and \emph{stale} for early failures, which keep zero estimates and are rarely resampled after the policy has improved. \textbf{(c)} A shared estimator propagates sparse feedback across configurations and tracks the policy, so the kernel samples tasks near the target success rate $q$.}
  \label{fig:overview}
  \vskip -0.1in
\end{figure*}

Scaling robot learning increasingly means scaling the task space: a single policy is trained across hundreds of thousands to millions of configurations of terrain, objects, and initial states \citep{rudin2022walk, handa2023dextreme, omnireset, zhang2026sgs}. Adaptive curricula make this tractable by spending experience where the policy is neither competent nor hopeless \citep{graves2017automated, portelas2020alpgmm, florensa2018goalgan}, and Success-Guided Sampling (SGS) does so with a simple recipe: track each configuration's success rate and sample near a target \citep{zhang2026sgs}. A curriculum should benefit from a richer pool. We observe the opposite (\cref{fig:results}a). On contact-rich nut threading with a fixed interaction budget, enlarging the pool from $32$K to $4$M configurations drops a per-task success-guided sampler from $34\%$ to $2\%$ held-out success, no better than uniform sampling, while recent feedback per configuration in \method{} runs falls $158$-fold.

The failure involves both the estimates and how they shape sampling. A success-guided curriculum is only as good as its map of the learner's competence, and per-task bookkeeping breaks this map in two ways (\cref{fig:overview}b). The map is \emph{blank}: many tasks in the $4$M pool remain unvisited, so the sampler cannot tell which unseen tasks lie at the frontier. And the map is \emph{stale}: a task that fails early receives a zero estimate and hence negligible sampling probability, so its estimate may go uncorrected, even after the policy has learned to solve it through practice on related tasks. Estimation and sampling reinforce each other, a failure mode we call \emph{stale-zero lock-in}. Against frozen-policy ground truth, $32\%$ of a $104$K-task locomotion pool is locked in this way: estimated at zero and unvisited for $4{,}000$ updates, yet solved in at least half of the trials. Replay methods counter staleness by forcing revisits \citep{jiang2021plr}, but revisits compete with coverage under a fixed budget.

The same observation suggests the remedy. A policy does not learn configurations in isolation; skills acquired on one task transfer to its neighbors, so competence varies smoothly over much of the task space, and the curriculum's estimate should transfer too. We introduce \method{} (Generalizing Interaction Feedback for Success Tracking), which treats success tracking as online function approximation over task configurations (\cref{fig:overview}c, \cref{fig:framework}). A shared neural estimator, trained on the binary outcomes of terminated training episodes with recency weighting, updates its predictions for the entire pool, including never-sampled configurations, whenever related tasks are observed, and plugs into the unchanged SGS sampling rule.

Across quadruped locomotion, dexterous in-hand manipulation, and nut threading with up to four million configurations, replacing per-task statistics by \method{} improves held-out success, by $11.9$ points on locomotion and by a mean margin over Grid-SGS that widens with pool size on nut threading ($54.6\%$ versus $31.1\%$ for the strongest non-neural baseline at $4$M). An audit of the estimated maps against $737$K frozen-policy rollouts, spanning three embodiments and pools from $32$K to $4$M configurations, supports the role of estimation. \method{}'s error stays low, it reduces false lock-in, and given task descriptors and SGS's own counts, it ranks locked tasks with $0.91$--$0.96$ rollout AUROC. The collected outcomes contain information about locked tasks that per-task bookkeeping discards. The analysis also marks what generalization cannot do: when successes in a region are scarce, \method{} may predict low success throughout it, and progress can hinge on exploration.

Our contributions are threefold:
\begin{itemize}
  \item We show how per-task competence maps can become blank or stale as the task pool grows, and we identify and quantify \emph{stale-zero lock-in}.
  \item We introduce \method{}, an online, recency-weighted shared success estimator that generalizes terminated-episode feedback across configurations in place of per-task statistics when task descriptors are available.
  \item We audit competence maps against frozen-policy ground truth across three robot domains and pools of up to $4$M configurations, showing that \method{}'s error stays low across the tested pools and its closed-loop gains are consistent with improved estimation, and we delineate where exploration becomes the bottleneck.
\end{itemize}

\section{Related Work}
\label{sec:related}

\paragraph{Scalable reinforcement learning for robotics.} Massively parallel simulation has made large-scale on-policy RL practical for robotic control \citep{makoviychuk2021isaacgym, rudin2022walk}. Training distributions are commonly shaped by hand-designed curricula, such as terrain and command curricula for locomotion \citep{rudin2022walk, margolis2022rapid}, initial-pose curricula for assembly \citep{tang2023industreal}, and performance-driven domain randomization for dexterous manipulation \citep{handa2023dextreme}, which rely on task-specific update rules. OmniReset constructs diverse reset distributions programmatically \citep{omnireset}, and SGS adaptively allocates experience across a given pool of configurations \citep{zhang2026sgs}.

\paragraph{Automatic curriculum learning.} Some methods adapt a distribution over a predefined task space according to learning progress \citep{matiisen2020teacher, portelas2020alpgmm} or performance relative to a target distribution \citep{klink2020spdrl}; others generate new environments through regret \citep{dennis2020ued} or level editing \citep{parkerholder2022accel}. Prioritized Level Replay revisits levels by estimated learning potential and counters score staleness by favoring levels not visited recently \citep{jiang2021plr}.

\paragraph{Success-based curricula.} Reverse curriculum generation and GoalGAN select starts or goals of intermediate difficulty from rollout success \citep{florensa2017reverse, florensa2018goalgan}; SFL prioritizes levels with high outcome variance $p(1-p)$ using additional evaluation rollouts \citep{rutherford2024no}. SGS maintains rolling per-configuration success rates from training episodes and reweights a fixed pool with a Beta-shaped kernel \citep{zhang2026sgs}, which avoids evaluation rollouts but ties each estimate to that configuration's visitation history; its authors identify learned or hierarchical scoring as a direction for larger task spaces.

\paragraph{Cross-task generalization in curricula.} ALP-GMM fits mixtures over task parameters and learning progress \citep{portelas2020alpgmm}, and VDS uses disagreement among goal-conditioned Q-functions \citep{zhang2020vds}. Skill-environment Bayesian networks \citep{hsiao2025automating} and PATH \citep{liu2026path} propagate competence through explicit task structure, and the setter-solver framework learns a success predictor to guide goal generation \citep{racaniere2020setter}. In RL for language models, PCL and GPS predict prompt difficulty with online or shared predictive models \citep{gao2026pcl, qu2026gps}. We study online success prediction as the estimator of a fixed-pool sampler when per-configuration feedback is sparse.

\section{Method}
\label{sec:method}

\begin{figure*}[t]
  \centering
  \includegraphics[width=\textwidth]{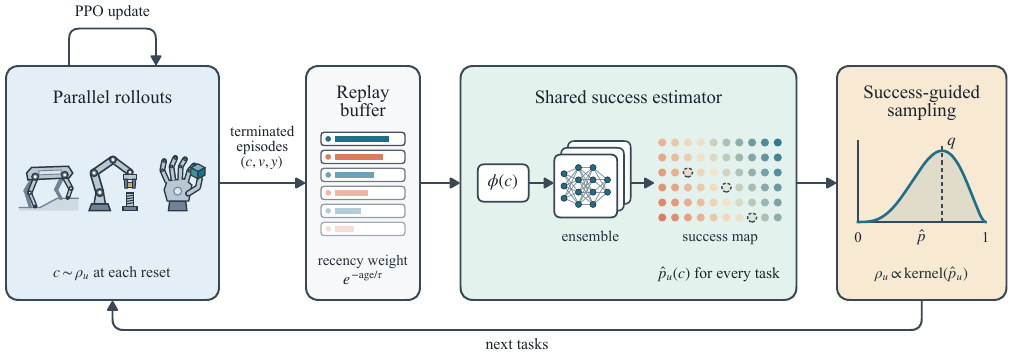}
  \vskip -0.06in
  \caption{\textbf{\method{} overview.} Parallel rollouts draw configurations from the curriculum $\rho_u$ at each reset; terminated episodes $(c, v, y)$ enter a replay buffer with recency weights $e^{-(u - v)/\recency}$; a shared ensemble maps encoded descriptors $\phi(c)$ to a success map $\hat{p}_u(c)$ over the entire pool, including never-sampled configurations (dashed); and the unchanged success-guided kernel, peaked at the target rate $q$, turns the map into the next sampling distribution. The policy is updated by PPO independently of the estimator.}
  \label{fig:framework}
  \vskip -0.1in
\end{figure*}

\subsection{Problem Formulation}
\label{sec:problem}

We consider reinforcement learning over a finite pool of task configurations $\TaskPool = \{\task_1, \ldots, \task_{\nTasks}\}$. Each configuration $\task$ specifies the conditions of a task, such as environment geometry, initial states, goal states, or physical parameters, and is described by a feature vector $\taskfeat \in \mathbb{R}^{\featdim}$. A single policy $\pi_\theta$ is trained across all configurations; the features are available to the curriculum but need not be observed by the policy. Training proceeds for $\totalupd$ updates $\upd \in \{0, \ldots, \totalupd-1\}$ with a fixed number of parallel environments; whenever an environment resets during update $\upd$, a configuration is drawn from a curriculum distribution $\SampleDist$ over $\TaskPool$.

Let $\pi_{\theta_u}$ denote the policy before update $\upd$, and let $Y(\xi, \task) \in \{0,1\}$ indicate whether an episode trajectory $\xi$ satisfies the success criterion of task $\task$. The current success probability of a task is
\begin{equation}
    p_u(\task) = \mathbb{E}_{\xi \sim \mathbb{P}_{\task}^{\pi_{\theta_u}}} \bigl[ Y(\xi, \task) \bigr],
    \label{eq:success_probability}
\end{equation}
where $\mathbb{P}_{\task}^{\pi_{\theta_u}}$ is the trajectory distribution induced by $\pi_{\theta_u}$ on task $\task$, defined for any configuration, including those outside $\TaskPool$. Curriculum learning aims to maximize final performance,
\begin{equation}
    \max_{\mathcal{A}} \; \mathbb{E}_{\mathrm{train}} \bigl[ J(\pi_{\theta_U}) \bigr],
    \qquad
    J(\pi_{\theta_U}) = \mathbb{E}_{\task \sim \mathcal{D}} \bigl[ p_U(\task) \bigr],
    \label{eq:objective}
\end{equation}
where the adaptive curriculum algorithm $\mathcal{A} = (\mathcal{A}_u)_{u=0}^{U-1}$ produces the distributions $\rho_u$, the outer expectation is over the stochasticity of training and of $\mathcal{A}$, and $\mathcal{D}$ is a target distribution that may include held-out configurations.

The success probabilities $p_u(\task)$ are not directly observable. Instead, the curriculum learner receives a history of binary episode outcomes,
\begin{equation}
    \mathcal{H}_u = \bigl( (\task_k, v_k, y_k) \bigr)_{k:\, v_k < u},
    \label{eq:feedback_history}
\end{equation}
where $\task_k \sim \rho_{a_k}$ is the configuration sampled at the beginning of episode $k$, $a_k$ and $v_k$ denote its starting and ending update indices, respectively, and $y_k$ is its binary success outcome. The curriculum may use only information available before update $\upd$, $\rho_u = \mathcal{A}_u(\mathcal{H}_u; \{\taskfeat\}_{\task \in \TaskPool})$.

Estimating $p_u(\task)$ from $\mathcal{H}_u$ is hard for two reasons. Feedback is \emph{sparse}: when the pool is large relative to the interaction budget, many configurations have few or no recent observations. Feedback is also \emph{non-stationary}: success probabilities change as the policy is updated. The two are coupled through the curriculum, which determines which configurations receive new feedback.

After an optional warm-up period, we consider success-guided curricula of the form
\begin{equation}
    \rho_u = g(\hat{p}_u),
    \label{eq:curriculum_mapping}
\end{equation}
where $\hat{p}_u$ is an estimate of $p_u$ over $\TaskPool$ computed from $\mathcal{H}_u$, and $g$ is a fixed mapping to a sampling distribution, instantiated with the SGS kernel (\cref{sec:sampling}). We focus on learning an estimator that generalizes across configurations and tracks the evolving policy from such feedback.

\subsection{Online Neural Success Estimation}
\label{sec:estimation}

\paragraph{Shared success estimation.}
\method{} models the policy's success probability as a shared function over the task space. Instead of estimating $p_u(\task)$ independently for each configuration, we learn a parameterized function that maps task features to success probabilities. Through parameter sharing, observations collected on a subset of configurations can inform predictions across the entire task pool.

We instantiate the estimator as an ensemble of $\nEns$ independently initialized neural networks \citep{lakshminarayanan2017ensembles}. Each member $f_{\psi_{m,u}}$ takes an encoded task descriptor $\phi(\task)$ as input and outputs a probability through a sigmoid activation. The estimated success probability is the ensemble mean,
\begin{equation}
    \hat{p}_u(\task) = \frac{1}{\nEns} \sum_{m=1}^{\nEns} f_{\psi_{m,u}}\bigl(\phi(\task)\bigr).
    \label{eq:ensemble_prediction}
\end{equation}
The shared parameterization allows predictions to change even for configurations that have not been revisited, while averaging across members is intended to reduce prediction variance. We use the ensemble mean directly as the success estimate. An alternative is to incorporate ensemble disagreement into the sampling scores, as in \method{}-Opt (\cref{app:baselines}).

\paragraph{Task representation.}
Task descriptors may contain heterogeneous features, including categorical attributes, continuous parameters, and periodic quantities. We construct an encoded descriptor $\phi(\task)$ from the raw features $\taskfeat$, using benchmark-appropriate normalization and representations. To facilitate the modeling of sharp variations in success probability, numerical features can be augmented with sinusoidal Fourier features \citep{tancik2020fourier}. For a standardized scalar feature $z$, the encoding is
\begin{equation}
    \gamma(z) = \bigl[\, z,\; \bigl(\sin(\pi f z), \cos(\pi f z)\bigr)_{f \in \mathcal{F}} \,\bigr],
    \label{eq:fourier_encoding}
\end{equation}
where $\mathcal{F}$ is a set of frequencies. The task descriptors and encoding choices for each benchmark are given in \cref{app:impl}.

\paragraph{Online supervision.}
The estimator learns directly from interaction feedback generated during policy training, without separate evaluation rollouts. We maintain a replay buffer $\Replay$ containing the most recent $L$ terminated episodes in $\mathcal{H}_u$, each stored as a tuple $(\task_k, v_k, y_k)$ of task configuration, ending update index, and binary outcome. Outcomes are assigned according to the task's success criterion upon episode termination. Episodes that remain ongoing at a policy update boundary are recorded only after they terminate, rather than being counted as failures.

Unlike a reward-based critic, the estimator predicts the probability of meeting the success criterion rather than a discounted return, at the level of configurations rather than states, independently of reward shaping.

\paragraph{Recency-weighted learning.}
As the policy evolves, historical outcomes may become less representative of its current capabilities. Retaining past observations provides additional supervision for rarely visited tasks, but treating all observations equally can let outdated feedback dominate the estimator. We therefore assign each episode an exponentially decaying weight according to its age,
\begin{equation}
    w_{k,u} = \exp\Bigl(-\frac{u - v_k}{\recency}\Bigr),
    \label{eq:recency_weight}
\end{equation}
where $\recency > 0$ sets the timescale over which historical feedback is discounted. For each ensemble member, we draw a minibatch $\mathcal{B}_{m,u}$ uniformly with replacement from $\Replay$ and minimize the recency-weighted binary cross-entropy
\begin{equation}
    \mathcal{L}_{m,u} =
    \frac{\sum_{k \in \mathcal{B}_{m,u}} w_{k,u}\, \ell_{\mathrm{BCE}}\bigl(f_{\psi_{m,u}}(\phi(\task_k)), y_k\bigr)}
         {\sum_{k \in \mathcal{B}_{m,u}} w_{k,u}},
    \label{eq:estimator_loss}
\end{equation}
where $\ell_{\mathrm{BCE}}(p, y) = -y \log p - (1-y) \log(1-p)$. Normalizing the weights within each minibatch preserves their relative contributions while removing the effect of a common scaling factor.

\subsection{Adaptive Curriculum Sampling}
\label{sec:sampling}

At each refresh, the estimator predicts $\hat{p}_u(\task)$ for every $\task \in \TaskPool$, including configurations without direct feedback. Following SGS \citep{zhang2026sgs}, these estimates are transformed into sampling weights by a Beta-shaped kernel,
\begin{equation}
    W_u(\task) = \bigl(\hat{p}_u(\task) + \eps\bigr)^{\conc \ptarget} \bigl(1 - \hat{p}_u(\task) + \eps\bigr)^{\conc (1 - \ptarget)},
    \label{eq:success_kernel}
\end{equation}
which peaks near the target success rate $\ptarget$, with concentration $\conc$ and stabilizer $\eps$. The weights are offset, tempered, and normalized,
\begin{equation}
    S_u(\task) = (W_u(\task) + \eps)^{1/\temp},\;
    \rho_u(\task) = \frac{S_u(\task)}{\sum_{\task' \in \TaskPool} S_u(\task')},
    \label{eq:curriculum_distribution}
\end{equation}
where the temperature $\temp \geq 1$ flattens the distribution. Optionally, a uniform floor $\eta$ mixes $\rho_u \leftarrow (1 - \eta)\rho_u + \eta / \nTasks$ to guarantee a minimum exploration rate; unless stated otherwise $\eta = 0$, as in SGS. Kernel parameters are listed in \cref{app:impl}.

Importantly, success-guided sampling depends on the absolute values of success estimates rather than solely on their relative ordering. An estimator that preserves difficulty rankings but systematically under- or overestimates the learner shifts sampling away from the intended success rate, so estimates must remain calibrated to the current policy.

\subsection{Training Procedure}
\label{sec:algorithm}

\begin{figure*}[t]
  \centering
  \includegraphics[width=\textwidth]{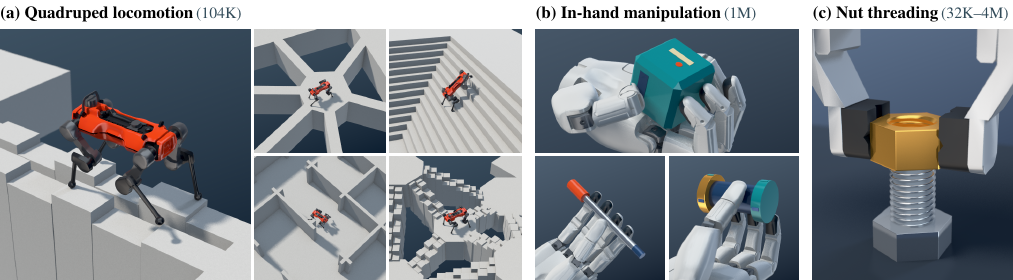}
  \vskip -0.025in
  \caption{\textbf{Illustrative renderings of the three benchmarks.} \textbf{(a)} ANYmal-D on a balance beam (left), radial beams, stairs, a maze, and islands. \textbf{(b)} The SharpaWave hand grasps a cube for reorientation, a rod for planar spin, and a spool for axial roll. \textbf{(c)} A Franka gripper aligns a nut with a bolt. The labels give the training pool sizes.}
  \label{fig:benchmarks}
  \vskip -0.08in
\end{figure*}

\method{} integrates online success estimation with PPO \citep{schulman2017ppo} in a closed loop (\cref{fig:framework}; \cref{alg:nsgs}, \cref{app:algorithm}). Configurations are assigned at resets according to the current curriculum distribution, subject to benchmark-specific constraints (\cref{app:impl}), and binary outcomes are appended to the replay buffer as episodes terminate. Every $R$ updates, each ensemble member takes $K$ gradient steps on \cref{eq:estimator_loss}. After a warm-up of $U_{\mathrm{warm}}$ updates, during which the initial distribution is retained while the estimator already learns, the ensemble scores the entire pool and the curriculum is recomputed by \cref{eq:success_kernel,eq:curriculum_distribution}; it is held fixed until the next refresh. The policy objective is independent of the estimator's supervised objective.

\section{Experiments}
\label{sec:experiments}

Our experiments ask three questions. Does a better competence map translate into a better curriculum, and does the benefit grow with the pool (\cref{sec:exp_efficiency})? Is the map itself better, across embodiments and scales (\cref{sec:exp_estimation})? And where does generalization stop helping (\cref{sec:exp_exploration})?

\subsection{Experimental Setup}
\label{sec:exp_setup}

\paragraph{Benchmarks.}
All benchmarks run in Isaac Lab with GPU-parallel PhysX and are evaluated on held-out configurations disjoint from training (\cref{fig:benchmarks}, \cref{app:impl}).
\textbf{Quadruped locomotion:} ANYmal-D navigates across $13$ families of 3D mesh terrain ($\nTasks = 104{,}000$), reimplementing the SGS locomotion setup \citep{zhang2026sgs} ($4{,}096$ environments, $5{,}000$ PPO updates, $2{,}080$ held-out routes, four seeds).
\textbf{Dexterous in-hand manipulation:} a $22$-DoF SharpaWave hand learns five task families from a pool of $10^6$ configurations ($10{,}000$ updates, $4.9 \times 10^8$ agent steps, $5{,}120$ hard held-out episodes, three seeds).
\textbf{Contact-rich nut threading:} a Franka arm threads M12, M16, or M20 nuts onto bolts, verified by helical engagement, with pools of $32$K, $1$M, and $4$M configurations and $3{,}456$ held-out tasks split equally into engaged, near-mouth, and free-space initial states (three seeds; $5{,}000$ updates for the main comparison, $6{,}000$ for continued training).

\paragraph{Baselines.}
We compare \textbf{Uniform}; \textbf{PLR} \citep{jiang2021plr}; \textbf{SGS} \citep{zhang2026sgs}, which keeps a window of $100$ outcomes per configuration; \textbf{Grid-SGS} and \textbf{$k$NN-SGS}, which pool outcomes over feature cells or the $32$ nearest recent episodes and represent hand-designed generalization; and \textbf{\method{}-Opt}, which includes one-sided ensemble optimism (\cref{app:baselines}). SGS, Grid-SGS, $k$NN-SGS, and \method{} share the sharp kernel within each domain. \textbf{SGS-default} uses the default kernel. Within a seed, all methods share initial weights, PPO settings, and rewards.

\begin{table*}[t]
  \caption{\textbf{Main results} on quadruped locomotion (four seeds) and dexterous in-hand manipulation (three seeds), with the sharp kernel shared by SGS, Grid-SGS, $k$NN-SGS, and \method{}: held-out success (\%) and normalized learning-curve AUC (mean $\pm$ s.d.). Clean success applies additional gait checks (\cref{app:impl_anymal}).}
  \label{tab:main}
  \vskip 0.04in
  \centering
  \small
  \setlength{\tabcolsep}{5pt}
  \begin{tabular}{lccccccc}
    \toprule
    & \multicolumn{4}{c}{Quadruped locomotion ($\nTasks = 104$K)} && \multicolumn{2}{c}{In-hand manipulation ($\nTasks = 1$M)} \\
    \cmidrule{2-5} \cmidrule{7-8}
    Method & Success @2k & Success @5k & Clean @5k & AUC && Success @10k & AUC \\
    \midrule
    Uniform              & $46.2 \pm 0.8$ & $57.6 \pm 3.9$ & $56.5 \pm 3.6$ & $0.434 \pm 0.011$ && $39.0 \pm 4.0$ & $0.284 \pm 0.010$ \\
    PLR                  & $47.2 \pm 4.3$ & $57.3 \pm 4.6$ & $55.8 \pm 4.5$ & $0.435 \pm 0.041$ && $36.7 \pm 2.1$ & $0.285 \pm 0.006$ \\
    SGS-default          & $51.4 \pm 3.2$ & $62.8 \pm 7.2$ & $60.0 \pm 6.5$ & $0.477 \pm 0.041$ && $34.7 \pm 6.3$ & $0.256 \pm 0.051$ \\
    SGS                  & $49.9 \pm 2.4$ & $63.3 \pm 3.3$ & $62.0 \pm 3.3$ & $0.470 \pm 0.022$ && $37.4 \pm 4.1$ & $0.256 \pm 0.041$ \\
    Grid-SGS             & $49.2 \pm 3.2$ & $58.4 \pm 5.0$ & $56.9 \pm 4.9$ & $0.463 \pm 0.031$ && $37.1 \pm 1.1$ & $0.258 \pm 0.018$ \\
    $k$NN-SGS            & $49.4 \pm 2.7$ & $58.3 \pm 4.2$ & $56.9 \pm 3.8$ & $0.464 \pm 0.024$ && $41.3 \pm 0.3$ & $0.309 \pm 0.025$ \\
    \method{}-Opt        & $63.8 \pm 2.4$ & $73.6 \pm 1.9$ & $63.6 \pm 15.4$ & $0.585 \pm 0.023$ && $40.8 \pm 5.2$ & $0.297 \pm 0.047$ \\
    \textbf{\method{}}   & $\mathbf{65.2 \pm 3.1}$ & $\mathbf{75.2 \pm 1.9}$ & $\mathbf{72.4 \pm 3.7}$ & $\mathbf{0.598 \pm 0.021}$ && $\mathbf{45.8 \pm 0.7}$ & $\mathbf{0.324 \pm 0.010}$ \\
    \bottomrule
  \end{tabular}
  \vskip -0.11in
\end{table*}

\begin{figure*}[t]
  \centering
  \includegraphics[width=\textwidth]{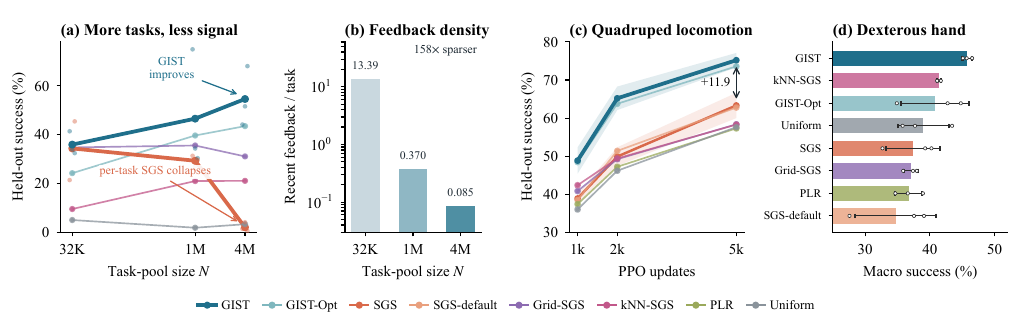}
  \vskip -0.09in
  \caption{\textbf{A better competence map yields a better curriculum, increasingly so as the pool grows.} \textbf{(a)} Nut threading: held-out success at $5{,}000$ updates vs.\ task-pool size (lines: means; dots: individual seeds for \method{} and SGS). Per-task SGS degrades to uniform-level performance at $4$M, whereas \method{} improves. \textbf{(b)} Mean recent effective feedback per configuration in \method{} runs (half-life $200$ updates; log scale); labels give the means at update $5{,}000$. \textbf{(c)} Quadruped locomotion (four-seed means, $\pm$ s.d.\ for \method{} and SGS). \textbf{(d)} Dexterous in-hand manipulation, final macro success (mean $\pm$ s.d.; dots: seeds).}
  \label{fig:results}
  \vskip -0.11in
\end{figure*}

\subsection{Does a Better Map Make a Better Curriculum?}
\label{sec:exp_efficiency}
\label{sec:exp_scaling}

\paragraph{Same sampling rule, better estimator.}
We compare the estimators under the same sharp kernel in \cref{tab:main}. On locomotion, \method{} reaches $75.2 \pm 1.9\%$ held-out success, $11.9$ points above SGS, and surpasses every non-neural method's final score by update $2{,}000$; its clean success remains high ($72.4\%$). The gains concentrate where solvability changes sharply across nearby configurations, such as balance beam ($+33.0$ points over the best non-neural method), radial beam ($+32.0$), and islands ($+23.0$), whereas SGS leads on the maze terrain (\cref{tab:terrains}). On in-hand manipulation, \method{} reaches $45.8 \pm 0.7\%$ macro success, $4.4$ points above $k$NN-SGS with all seeds above $45\%$, driven by fingertip lift ($+18.4$) and polyhedron reorientation ($+9.2$; \cref{tab:dex_family}). Hand-designed pooling is brittle: Grid-SGS and $k$NN-SGS start fast on locomotion but finish below SGS, while $k$NN-SGS is competitive on the smoother in-hand space.

\begin{table}[t]
  \caption{\textbf{Nut threading across pool sizes}: held-out success (\%) at $5{,}000$ updates (mean $\pm$ s.d., three seeds per entry, dashes for unevaluated settings); right: near-mouth (NM) and free-space (FS) tiers at $4$M. Bottom: $6{,}000$ updates.}
  \label{tab:franka}
  \vskip 0.03in
  \centering
  \footnotesize
  \renewcommand{\arraystretch}{0.94}
  \setlength{\tabcolsep}{2.6pt}
  \resizebox{\columnwidth}{!}{%
  \begin{tabular}{lccccc}
    \toprule
    Method & $32$K & $1$M & $4$M & NM@$4$M & FS@$4$M \\
    \midrule
    Uniform        & $5.0 \pm 7.8$ & $1.8 \pm 1.8$ & $3.3 \pm 0.8$ & $0.0$ & $0.0$ \\
    PLR            & --- & --- & $9.8 \pm 4.2$ & $0.6$ & $0.0$ \\
    SGS-default    & --- & --- & $0.7 \pm 1.0$ & $0.0$ & $0.0$ \\
    SGS            & $34.3 \pm 12.1$ & $29.3 \pm 2.2$ & $2.0 \pm 1.9$ & $0.0$ & $0.0$ \\
    Grid-SGS       & $34.8 \pm 16.6$ & $35.5 \pm 3.6$ & $31.1 \pm 6.9$ & $7.4$ & $1.7$ \\
    $k$NN-SGS      & $9.5 \pm 3.3$ & $21.0 \pm 9.7$ & $21.1 \pm 13.0$ & $10.0$ & $2.1$ \\
    \method{}-Opt  & $24.2 \pm 5.7$ & $39.6 \pm 6.1$ & $43.5 \pm 13.0$ & $29.5$ & $12.7$ \\
    \textbf{\method{}} & $\mathbf{35.9 \pm 4.8}$ & $\mathbf{46.5 \pm 24.7}$ & $\mathbf{54.6 \pm 12.3}$ & $\mathbf{49.0}$ & $\mathbf{23.6}$ \\
    \midrule
    Grid-SGS @$6$k & $40.4 \pm 17.6$ & $40.3 \pm 6.8$ & $35.8 \pm 3.6$ & $12.0$ & $2.3$ \\
    \method{} @$6$k & $\mathbf{44.6 \pm 11.4}$ & $\mathbf{53.4 \pm 29.7}$ & $\mathbf{63.1 \pm 13.8}$ & $\mathbf{60.8}$ & $\mathbf{36.1}$ \\
    \bottomrule
  \end{tabular}}
  \vskip -0.11in
\end{table}

\paragraph{The mean benefit grows with the pool.}
Nut threading varies the pool size under a fixed budget (\cref{fig:results}a, \cref{tab:franka}). With $32$K configurations, per-task statistics remain informative: \method{} ($35.9\%$) is on par with SGS ($34.3\%$) and Grid-SGS ($34.8\%$), with lower seed-to-seed standard deviation. As the pool grows, per-task SGS degrades while \method{} improves: at $1$M it leads SGS by $17.3$ points, and at $4$M it reaches $54.6\%$ against $31.1\%$ for Grid-SGS and $2.0\%$ for SGS, which concentrates sampling on unvisited configurations and performs no better than uniform sampling; SGS-default ($0.7\%$) and PLR ($9.8\%$) also rarely succeed beyond the engaged tier (\cref{tab:franka_full}). At update $6{,}000$, $20.9\%$ of the $4$M configurations still have no completed episodes under SGS, yet they receive $99.78\%$ of its sampling probability (full-pool means over three seeds). The gain comes mainly from the hard tiers: at $4$M, \method{} solves $49.0\%$ of near-mouth and $23.6\%$ of free-space tasks, compared with at most $10.0\%$ and $2.1\%$ for the non-neural baselines. Training to $6{,}000$ updates widens the mean gap over Grid-SGS: \method{} rises to $44.6\% \to 53.4\% \to 63.1\%$ across pool sizes (best seeds $86.9\%$ at $1$M and $78.6\%$ at $4$M), whereas Grid-SGS reaches $40.4\% \to 40.3\% \to 35.8\%$. At $32$K, SGS reaches $42.2\%$ at this budget. \Cref{fig:results}(b) shows why: from $32$K to $4$M, recent feedback per configuration in \method{} runs falls $158\times$ at $5{,}000$ updates (\cref{tab:density}). Per-task maps go blank in exactly this regime, whereas a shared map keeps improving from the feedback that remains.

\textbf{Takeaway.} With the selection rule held fixed, the mean advantage over Grid-SGS grows as direct feedback becomes scarce. At $5{,}000$ updates, all three paired gains at $4$M are positive ($+20.7$, $+18.5$, $+31.4$ points). At $1$M one seed accounts for most of the gain ($+35.5$, $+1.9$, $-4.4$ points).

\begin{figure*}[t]
  \centering
  \includegraphics[width=\textwidth]{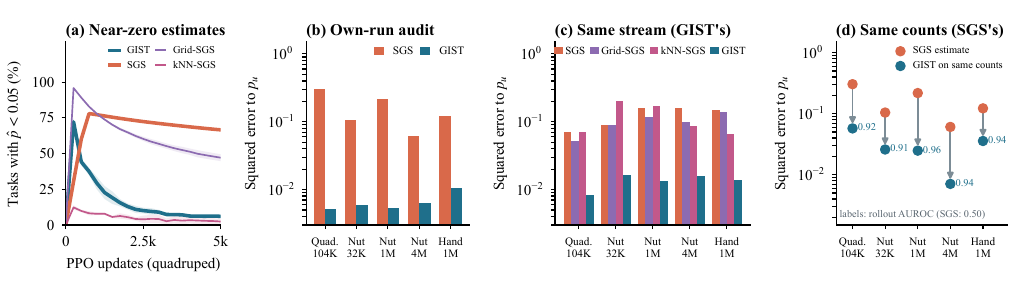}
  \vskip -0.08in
  \caption{\textbf{Auditing the competence map across embodiments and scales} (squared error to the frozen-policy success probability; log scale). \textbf{(a)} Share of the quadruped pool with near-zero estimates over training (four seeds). \textbf{(b)} Each method audited on its own run: \method{}'s error is approximately $0.005$--$0.011$ across units. \textbf{(c)} All estimators replayed on the same \method{} feedback stream. \textbf{(d)} SGS counts given to \method{} without timestamps. Labels give rollout AUROC on locked tasks (\cref{tab:dirB}). Panels (b)--(d) use three seeds per unit, with $737{,}280$ rollouts in total.}
  \label{fig:crossbench}
  \vskip -0.11in
\end{figure*}

\subsection{Auditing the Competence Map}
\label{sec:exp_estimation}

Closed-loop success conflates an estimator with the data it induces. We therefore audit the maps directly, scoring estimates against the true success probability of frozen policies across all five benchmark units, from $32$K to $4$M configurations and three embodiments ($45$ checkpoints from $39$ runs, $737{,}280$ rollouts). For each checkpoint, $1{,}024$ stratified configurations are rolled out $16$ times, and errors are corrected for finite-rollout variance and importance-weighted to the full pool (\cref{app:shadow}). We use three protocols of increasing control: each method's own run; all estimators replayed on the same \method{} feedback stream; and SGS's own per-configuration counts handed to \method{}.

\begin{table}[t]
  \caption{\textbf{Competence-map audit across benchmarks} (three seeds each). Left: each method on its own run, squared error (SE) and false lock-in ($\hat{p} < 0.05$ but $p_u \ge 0.5$; \% of pool). Right: rollout AUROC on locked tasks from SGS counts (no timestamps). SGS checkpoints match across blocks (\cref{tab:dirB}).}
  \label{tab:crossbench}
  \vskip 0.04in
  \centering
  \footnotesize
  \setlength{\tabcolsep}{2.8pt}
  \resizebox{\columnwidth}{!}{%
  \begin{tabular}{lcccccc}
    \toprule
    & \multicolumn{2}{c}{SE (own run)} & \multicolumn{2}{c}{False lock-in} & \multicolumn{2}{c}{Same counts} \\
    \cmidrule(lr){2-3} \cmidrule(lr){4-5} \cmidrule(lr){6-7}
    Unit & SGS & \method{} & SGS & \method{} & SE: SGS$\,\to\,$\method{} & AUROC \\
    \midrule
    Quadruped $104$K & .305 & \textbf{.005} & $34.4$ & $\mathbf{0.04}$ & $.305 \to \mathbf{.057}$ & $.923$ \\
    Nut $32$K        & .105 & \textbf{.006} & $14.8$ & $\mathbf{0.06}$ & $.105 \to \mathbf{.026}$ & $.914$ \\
    Nut $1$M         & .218 & \textbf{.005} & $27.75$ & $\mathbf{0.01}$ & $.218 \to \mathbf{.025}$ & $.962$ \\
    Nut $4$M         & .061 & \textbf{.006} & $0.85$ & $\mathbf{0.04}$ & $.061 \to \mathbf{.007}$ & $.943$ \\
    Hand $1$M        & .123 & \textbf{.010} & $13.8$ & $\mathbf{0.04}$ & $.123 \to \mathbf{.036}$ & $.938$ \\
    \bottomrule
  \end{tabular}}
  \vskip -0.11in
\end{table}

\paragraph{The map stays accurate across scales.}
On its own runs, \method{}'s squared error ranges from about $0.005$ to $0.011$ (\cref{fig:crossbench}b, \cref{tab:crossbench}), and on nut threading it remains low from $32$K to $1$M to $4$M configurations ($0.0058$, $0.0054$, $0.0063$ at $6$k), although recent feedback per configuration at $5$k falls $158\times$ over the same range. SGS's squared error is about $10$--$60\times$ higher. Outside $4$M nut threading it falsely locks $14$--$34\%$ of the pool, against at most $0.06\%$ for \method{}. At $4$M, SGS falsely locks only $0.85\%$: here unvisited configurations dominate sampling. Replaying estimators on the same \method{} stream fixes the policy and the source of feedback (\cref{fig:crossbench}c): \method{} outperforms the non-neural estimators in every unit, $5$--$12\times$ below SGS, and on never-visited configurations its error is $0.005$--$0.025$ against $0.16$--$0.24$ for SGS (\cref{tab:dirA}).

\paragraph{The information was already there.}
The most direct test gives \method{} task descriptors and the per-configuration success and attempt counts that SGS collected, without timestamps (\cref{fig:crossbench}d). Reading the same counts as samples of one function rather than as independent tables cuts the error by $71$--$89\%$ in all five units and ranks SGS's locked tasks with $0.91$--$0.96$ rollout AUROC, where SGS is at chance. On locomotion the counts-only error is $0.0575$, compared with $0.0233$ when replay retains the original order with uniform loss weights (\cref{tab:estimation}). At $4$M the AUROC measures ranking of rare successful rollouts. Only one seed has any locked probes with at least eight successes in sixteen trials.

\paragraph{A good map errs in neither direction.}
Avoiding zeros is not enough. On $1$M nut threading, $k$NN-SGS almost never predicts near-zero success ($0.15\%$ of the pool), yet it overestimates by $9.3$ points on average, consistent with extrapolation from easy neighbors; its calibration error is $9\times$ that of \method{}, and its policy reaches only $22.5\%$ true success against $52.1\%$ for \method{}. Grid-SGS and SGS err in the opposite direction, with false lock-in of $16.0\%$ and $27.75\%$. The learned estimator has small errors in both directions (\cref{tab:crossbench_full}).

\paragraph{Calibration and ranking.}
On the shared locomotion stream, removing recency weighting barely changes the rollout ranking (AUROC $0.973$ vs.\ $0.975$) but inflates calibration error $4.9\times$; because the kernel reads absolute values (\cref{sec:sampling}), the sampling mass on mastered tasks ($p_u>0.8$) rises from $60\%$ to $79\%$, consistent with the closed-loop drop in \cref{sec:exp_ablation}. The map also degrades gracefully under subsampling: with $10\%$ of the feedback, \method{} identifies frontier tasks better (AUROC $0.824$) than any non-neural estimator with all of it (best $0.799$; \cref{app:mechanism}).

\textbf{Takeaway.} Across the five units, \method{}'s map stays accurate and it ranks locked tasks using descriptors and SGS counts.

\subsection{Where Generalization Stops Helping}
\label{sec:exp_exploration}

\begin{figure}[t]
  \centering
  \includegraphics[width=\columnwidth]{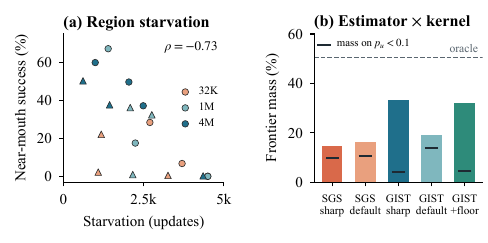}
  \vskip -0.08in
  \caption{\textbf{Region-level starvation is an exploration problem.} \textbf{(a)} Longest streak with near-mouth sampling probability below $1\%$ vs.\ held-out near-mouth success, for all $18$ nut-threading runs of \method{} ($\circ$) and \method{}-Opt ($\triangle$); Spearman $\rho = -0.73$. \textbf{(b)} Offline counterfactual on the locomotion stream: sampling mass on the learning frontier ($0.2 \le p_u \le 0.8$, bars) and on low-success tasks ($p_u < 0.1$, ticks) for each estimator--kernel pair; dashed line: oracle estimates with the sharp kernel.}
  \label{fig:exploration}
  \vskip -0.11in
\end{figure}

\paragraph{From task-level to region-level lock-in.}
Generalization can release a task when related tasks provide evidence of progress. It cannot create evidence where none exists. On nut threading, almost every \method{} run, including the best ones, passes through a phase after mastering the engaged tier in which near-mouth sampling probability falls below $1\%$. The longest such streak correlates with the outcome (\cref{fig:exploration}a; $\rho = -0.73$). Three of six runs with streaks of at most $1{,}500$ updates solve over half of near-mouth tasks. All three with streaks over $4{,}200$ updates reach only $0.09$--$0.35\%$. This variation accompanies the large variance at $1$M in \cref{tab:franka}. Planar spin also receives little practice ($4.5\%$ of steps, $0.7\%$ success).

\paragraph{Limited evidence and exploration.}
In these three runs, mean near-mouth predictions are within $0.28$ points of held-out tier success at $5$k. In the $4$M \method{}-Opt run with seed $202$, the $68$ near-mouth configurations with successes in the buffer have a mean prediction of $34\%$, but the tier average is only $0.07\%$. A sharp kernel rarely samples this region. In the locomotion replay, flattening the kernel lowers \method{}'s frontier mass from $33\%$ to $19\%$ and more than triples the mass on low-success tasks (\cref{fig:exploration}b), and in nut threading neither a late kernel switch nor a static uniform floor fully removed starvation within the observed budgets (\cref{app:exploration}). \textbf{Takeaway.} Estimation and exploration are separate problems: accurate tier averages can coexist with insufficient exploration.

\subsection{Ablations and Computational Cost}
\label{sec:exp_ablation}
\label{sec:exp_cost}

On locomotion, removing recency weighting lowers held-out success by $3.6$ points and AUC by $5.3$ points across three paired seeds (\cref{tab:recency}). Among the remaining components (\cref{tab:components}, three seeds each), the default kernel causes the largest drop ($-4.8$ points against a same-hardware control), removing Fourier features costs $1.4$ points on average, and one ensemble member performs similarly to five at this feedback density. The sampler accounts for $1.35\%$ of update time on locomotion and $2.27\%$ at $4$M (vs.\ $8.38\%$ for $k$NN-SGS), with smaller state than SGS (\cref{tab:cost}).

\section{Conclusion and Limitations}
\label{sec:conclusion}

A success-guided curriculum is only as good as its map of what the policy can currently do. As task pools grow, per-task maps go blank and stale, and the curriculum degrades toward uniform sampling exactly when it is needed most. Treating success tracking as online function approximation over the task space restores the map: \method{}'s error stays low across the three nut-threading pool sizes, it ranks tasks using descriptors and per-task counts, and it improves mean held-out success across three robot domains.

\paragraph{Limitations.}
Generalization cannot create evidence: when successes in a region are rare, \method{} can predict low success there, and a sharp kernel can starve the region. Neither a flatter kernel nor a static uniform floor fully resolved this within the observed budgets, so adaptive exploration toward regions with little positive evidence is an important direction. A shared estimator can also lag where solvability depends on discrete structure that the descriptors encode poorly, as on the maze terrain, and recency weighting assumes that the sampler keeps covering the pool broadly.

\section*{Acknowledgements}

The computations in this paper were supported by Tongji University Intelligent Computing Center.

\bibliographystyle{abbrvnat}
\bibliography{references}

\newpage
\appendix
\onecolumn
\makeatletter
\setlength{\@fptop}{0pt}
\setlength{\@fpsep}{14pt}
\setlength{\@fpbot}{0pt plus 1fil}
\makeatother
\section{Implementation Details}
\label{app:impl}

\subsection{\method{} and Shared Settings}
\label{app:impl_gist}

\Cref{tab:hyperparams} lists the estimator and kernel settings shared across benchmarks. The ensemble is refreshed every $R$ updates; during the first $U_{\mathrm{warm}}$ updates configurations are sampled uniformly while the estimator is already trained. Episodes that span several PPO updates are recorded with the update in which they terminate, so that each outcome approximates the policy over that period rather than a single frozen policy.

\begin{table}[!htb]
  \caption{\method{} and kernel settings.}
  \label{tab:hyperparams}
  \vskip 0.05in
  \centering
  \small
  \begin{tabular}{ll}
    \toprule
    Setting & Value \\
    \midrule
    Ensemble & $\nEns = 5$ MLPs, $3 \times 256$ ReLU, sigmoid output \\
    Optimizer & Adam, learning rate $3 \times 10^{-4}$, batch $4{,}096$ \\
    Estimator steps per refresh & $K = 20$ per member \\
    Refresh interval, warm-up & $R = 5$ (locomotion, in-hand) or $1$ (nut threading); $U_{\mathrm{warm}} = 20$ updates \\
    Replay buffer & latest $L = 10^6$ terminated episodes \\
    Recency scale & $\recency = 100$ updates \\
    Sharp kernel (SGS, Grid, $k$NN, \method{}) & $\ptarget = 0.66$, $\conc = 5$, $\temp = 2$, $\eps = 10^{-8}$ ($10^{-4}$ on in-hand) \\
    Default kernel (SGS-default) & $\ptarget = 0.50$, $\conc = 1$, $\temp = 2$, $\eps = 10^{-4}$ \\
    \bottomrule
  \end{tabular}
\end{table}

\subsection{Quadruped Locomotion}
\label{app:impl_anymal}

\paragraph{Task pool.} The ANYmal-D robot navigates to goals on $13$ families of 3D triangle-mesh terrain (gap, pit, radial beam, stairs, parallel box, balance beam, stepping stones, jump box, maze, contour, islands, climb box, and inverted slope), simulated at $200$\,Hz with a $50$\,Hz control rate. Each family has ten difficulty levels and two geometry seeds, giving $260$ tiles of $10 \times 10$\,m. The pool contains $104{,}000$ start--goal configurations, $400$ per tile. The held-out set contains $2{,}080$ full-crossing routes, $160$ per family, sharing no start or goal positions with the training pool.

\paragraph{Descriptors.} Each configuration is described by $22$ raw features: a $13$-dimensional one-hot terrain family, the difficulty level, planar start and goal coordinates, the start--goal distance and height difference, and two angles for start heading and goal bearing. Angles are mapped to sine and cosine, continuous columns are standardized, and Fourier features with $\mathcal{F} = \{1, 2\}$ (\cref{eq:fourier_encoding}) are appended to every standardized continuous column, giving $68$ inputs. The geometry seed of a tile is not part of the descriptor.

\paragraph{Training and evaluation.} All methods train the same PPO policy for $5{,}000$ updates with $4{,}096$ environments (about $4.9 \times 10^8$ control steps). The actor observes proprioception, the goal in the body frame, and a $23 \times 15$ height scan; the critic additionally receives privileged contact information. Deterministic evaluation uses all routes at $500$ and every $1{,}000$ updates. Normalized trapezoidal AUC starts at $(0,0)$ in \cref{tab:main} ($600$ updates in-hand) and at $500$ in the ablations. We additionally evaluate $16$ fixed \emph{strict routes} at difficulty level $5$: one held-out route per terrain family from the first geometry seed, a second stairs route from the other geometry seed, and two further island routes. A strict route counts as passed only if the robot reaches the goal and then remains stably standing there for $3.0$\,s ($150$ control steps) without failure. \emph{Clean success} additionally requires that the left hind foot ends on its own side of the body midline and that no hip abduction joint stays at its limit for $20$ or more consecutive control steps.

\paragraph{Reimplementation.} We follow the terrain families, difficulty levels, and start--goal construction described for the SGS locomotion setup \citep{zhang2026sgs}. Because the original implementation is not public, reward terms, observation design, PPO hyperparameters, and the held-out route set are our own, and absolute success rates are not directly comparable with those reported by \citet{zhang2026sgs}. All samplers are compared within our implementation under identical settings.

\subsection{Dexterous In-Hand Manipulation}
\label{app:impl_dexhand}

\paragraph{Task pool and descriptors.} A $22$-DoF SharpaWave hand is trained on five task families with $12$ rigid assets each ($60$ assets). Every configuration shares a four-dimensional physical prefix (wrist pitch and roll, object mass, and friction coefficient) and adds family-specific features (\cref{tab:dex_desc}). For polyhedron reorientation and fingertip lift, goal rotations are canonicalized by the object's discrete rotational symmetry group (from $\mathrm{O}$ with $24$ elements down to the trivial group) and represented by the first two columns of the rotation matrix. The raw descriptor ($80$ dimensions) concatenates a family one-hot with five non-overlapping family blocks ($17 + 13 + 12 + 15 + 18 = 75$), zero outside the active family. For \method{}, each active block is Fourier-encoded within its family ($\mathcal{F} = \{1, 2\}$), giving $5 + 5 \times 75 = 380$ inputs. Within each family, Grid-SGS bins asset ID and physical coordinates ($8$ bins per continuous axis), and $k$NN-SGS uses standardized features ($k=32$). Estimates are merged before weighting. The pool contains $10^6$ configurations, and evaluation uses $5{,}120$ hard held-out episodes ($1{,}024$ per family), reporting the macro average over families.

\begin{table}[!htb]
  \caption{Per-family descriptors for dexterous in-hand manipulation (before encoding). All families also include the shared physical prefix (pitch, roll, mass, friction).}
  \label{tab:dex_desc}
  \vskip 0.05in
  \centering
  \small
  \begin{tabular}{llcc}
    \toprule
    Family & Family-specific features & Asset types & Dim. \\
    \midrule
    Polyhedron reorientation & box extents $(l_x, l_y, l_z)$; canonicalized goal rotation ($6$D) & 4 & 17 \\
    Planar spin & length, shaft radius, end radius, signed COM offset, target angle & 4 & 13 \\
    Axial roll & outer radius, core radius, length, signed COM offset, target angle & 3 & 12 \\
    In-hand translation & extents $(l_x, l_y, l_z)$, initial offset $(dx, dy)$, goal offset $(dx, dy)$ & 4 & 15 \\
    Fingertip lift & extents $(l_x, l_y, l_z)$, target lift height; canonicalized goal rotation ($6$D) & 4 & 18 \\
    \bottomrule
  \end{tabular}
\end{table}

\paragraph{Reset assignment.} Isaac Lab binds collision geometry to each parallel environment at construction, so assets cannot be swapped at reset. Each of the $2{,}048$ environment slots therefore holds one asset per family, assigned deterministically as $(s_f \cdot \text{slot} + o_f) \bmod 12$ with strides $s = (1, 5, 7, 5, 7)$ and offsets $o = (0, 1, 2, 4, 5)$, which covers all $60$ family--asset pairs. At each reset, the sampler proposes configurations, and a budget router assigns them to idle slots in four priority levels: queued exact (family, asset) matches from earlier rounds (up to $128$ per key), new exact matches, re-draws within the same family restricted to the slot's asset according to the current sampling probabilities, and, only if no compatible asset exists, draws from other families weighted by their total sampling probability. Sampling counts are recorded only for the configurations actually executed. Inactive objects are parked below the hand with gravity disabled; each reset draws one of $8$ precomputed stable grasps, re-anchors rotation goals to the drawn grasp, tilts the wrist by the configured pitch and roll, and applies the configured mass, friction, and center of mass. Evaluation uses a deterministic matching that executes each held-out configuration exactly once.

\paragraph{PPO settings.} Simulation runs at $240$\,Hz with a $60$\,Hz control rate; episodes last $8$\,s ($480$ steps). Actions are $22$ relative joint-target increments (scale $0.035$). The $175$-dimensional palm-frame observation contains joint states, previous actions, fingertip positions and contacts, palm contact, gravity, time, family one-hot, object pose and velocity, goal and progress, and privileged physical and geometric parameters. Actor and critic are MLPs with $[512, 512, 256]$ ELU layers; the actor has a learned state-independent $\sigma$ (initially $0.5$, clipped to $[0.08,1.0]$), and the critic has one output head per family. Observations use running normalization, returns use per-family running normalization with matching rescaling of the critic head, and advantages are normalized per family. We use $2{,}048$ environments $\times$ $24$ steps per update, Adam with an initial learning rate of $3 \times 10^{-4}$ adapted to a KL range of $[0.006, 0.024]$, $5$ epochs of $4$ minibatches, $\gamma = 0.99$, $\lambda = 0.95$, clip $0.2$, clipped value loss (coefficient $1.0$), a bound loss on action means ($0.05$), entropy coefficient $0.005$, and gradient-norm clipping at $1.0$. \method{}, \method{}-Opt and $k$NN-SGS refresh every $5$ updates, the others every update. Kernel settings follow \cref{tab:hyperparams,app:baselines}.

\subsection{Contact-Rich Nut Threading}
\label{app:impl_franka}

\paragraph{Task pool and descriptors.} The Franka task requires helically consistent engagement. The $12$ variants combine three nut sizes (M12, M16, M20), two pitches, and two clearances. All pools use the same $19$ descriptors (\cref{tab:franka_desc}), standardized on the $4$M pool without Fourier features. The $32$K and $1$M pools use stratified prefixes. The $3{,}456$ held-out tasks split equally among engaged (nut on thread), near-mouth (nut near bolt mouth), and free-space (grasp, align, and thread) starts.

\begin{table}[!htb]
  \caption{Nut-threading descriptors (all standardized over the parent pool before use).}
  \label{tab:franka_desc}
  \vskip 0.05in
  \centering
  \small
  \begin{tabular}{cll}
    \toprule
    Index & Descriptor & Definition \\
    \midrule
    0--1 & fixture position & $(x - 0.54)/0.12$, $\; y / 0.20$ (bolt base, m) \\
    2--3 & fixture yaw & $\cos\psi$, $\sin\psi$ \\
    4 & radial offset & $\log(1 + r / c)$, with nominal radial clearance $c$ \\
    5--6 & offset azimuth & cosine and sine of the radial offset direction \\
    7 & axial height & $\mathrm{sign}(z) \log(1 + |z| / \text{pitch})$ \\
    8 & tilt & $\log(1 + \text{tilt} / \text{tilt limit})$ \\
    9--10 & helical phase error & cosine and sine of the thread-phase misalignment \\
    11 & grasp lateral offset & $\log(1 + \|g_{xy}\| / c)$ \\
    12 & grasp axial offset & $\operatorname{asinh}(g_z / \text{nut height})$ \\
    13 & grasp attitude error & attitude error $/ 0.15$ \\
    14 & finger clearance & $\operatorname{sign}(d)\log(1+|d|)$, $d=(\mathrm{gap}-\mathrm{grasp\ width})/(1\,\mathrm{mm}\cdot s_{xy})$ \\
    15--17 & geometry variant (discrete) & $s_{xy}=\mathrm{diameter}/(16\,\mathrm{mm})$; pitch / diameter; clearance / diameter \\
    18 & goal turns & goal depth / thread pitch ($0.42$--$0.78$ turns) \\
    \bottomrule
  \end{tabular}
\end{table}

\paragraph{PPO settings.} Physics runs at $200$\,Hz ($64$ position iterations) with a $25$\,Hz control rate; episodes last $10$\,s ($250$ steps), with a $7$-dimensional relative inverse-kinematics action. The policy observes arm and finger joint positions, the previous action, four relative-pose features (fingertip to mount, grasp to fingertip, goal to fingertip, and the helical coupling between held and fixed parts), and the task condition; the critic additionally observes joint, end-effector, and nut velocities, remaining time, and contact forces. Actor and critic are MLPs with $[512, 256, 128, 64]$ ELU layers and normalized observations; the policy uses a state-dependent Gaussian with initial standard deviation $0.5$ bounded to $[0.04, 0.7]$. We use $4{,}096$ environments $\times$ $32$ steps per update ($131{,}072$ steps), $5{,}000$ or $6{,}000$ updates, Adam with an initial learning rate of $3 \times 10^{-4}$ and adaptive schedule (target KL $0.015$), $5$ epochs of $4$ minibatches, $\gamma = 0.99$, $\lambda = 0.95$, clip $0.2$, clipped value loss (coefficient $1.0$), no entropy bonus, and gradient-norm clipping at $1.0$. Samplers are updated after every PPO update; \method{} uses the sharp kernel with $\recency = 100$ and a $10^6$-episode buffer, and \method{}-Opt uses $\beta = 0.25$, $\recency = 80$, a $5 \times 10^5$-episode buffer, and a $1\%$ uniform floor.

\FloatBarrier
\section{Training Algorithm}
\label{app:algorithm}

\begin{algorithm}[!htb]
  \caption{\method{}: Generalizing Interaction Feedback for Success Tracking}
  \label{alg:nsgs}
  \begin{algorithmic}[1]
    \STATE {\bfseries Input:} task pool $\TaskPool$, encoded descriptors $\phi(\task)$, training budget $\totalupd$, ensemble size $\nEns$, replay capacity $L$, recency scale $\recency$, refresh interval $R$, estimator steps $K$, warm-up duration $U_{\mathrm{warm}}$, sampling rule $g$
    \STATE Initialize policy $\pi_{\theta_0}$, ensemble $\{\psi_{m,0}\}_{m=1}^{\nEns}$, replay buffer $\mathcal{R} \leftarrow \emptyset$, and initial curriculum $\rho_0$
    \FOR{$\upd = 0, \ldots, \totalupd - 1$}
      \STATE Collect rollouts with $\pi_{\theta_u}$, assigning tasks at resets according to $\rho_u$
      \STATE Append terminated episodes $(\task_k, \upd, y_k)$ to $\mathcal{R}$, retaining the most recent $L$ entries
      \STATE Update $\theta_u \rightarrow \theta_{u+1}$ with PPO
      \STATE Carry forward $\psi_{m,u+1} \leftarrow \psi_{m,u}$ for all $m$, and $\rho_{u+1} \leftarrow \rho_u$
      \IF{$(\upd + 1) \bmod R = 0$ \textbf{and} $\mathcal{R} \neq \emptyset$}
        \FOR{$m = 1, \ldots, \nEns$}
          \STATE Take $K$ gradient steps on $\mathcal{L}_{m,u+1}$ (\cref{eq:estimator_loss}) with minibatches from $\mathcal{R}$, updating $\psi_{m,u+1}$
        \ENDFOR
        \IF{$\upd + 1 \geq U_{\mathrm{warm}}$}
          \STATE Compute $\hat{p}_{u+1}(\task)$ for all $\task \in \TaskPool$ by \cref{eq:ensemble_prediction}
          \STATE Refresh $\rho_{u+1} \leftarrow g(\hat{p}_{u+1})$ by \cref{eq:success_kernel,eq:curriculum_distribution}
        \ENDIF
      \ENDIF
    \ENDFOR
    \STATE {\bfseries Return:} trained policy $\pi_{\theta_U}$
  \end{algorithmic}
\end{algorithm}

\section{Baselines}
\label{app:baselines}

\paragraph{Per-task and pooling estimators.} \textbf{SGS} uses the last $100$ outcomes per task (unseen prior $0.5$), \textbf{Grid-SGS} per cell ($6{,}426$ occupied on locomotion). \textbf{$k$NN-SGS} uses $32$ neighbors from up to $16{,}384$ candidates among the latest $10^5$ episodes, with inverse-distance and recency weights ($\tau=50$) and a unit-weight $0.5$ prior. \textbf{PLR} mixes staleness ($\rho=0.3$) with absolute TD error (family-normalized in-hand) or absolute return--value difference (nut threading).

\paragraph{\method{}-Opt.} This variant replaces the ensemble mean by a one-sided optimistic estimate,
\begin{equation}
  \tilde{p}_u(\task) =
  \begin{cases}
    \min\bigl(\ptarget_u,\, \hat{p}_u(\task) + \beta \hat{\sigma}_u(\task)\bigr), & \hat{p}_u(\task) < \ptarget_u, \\
    \hat{p}_u(\task), & \text{otherwise},
  \end{cases}
\end{equation}
where $\hat{\sigma}_u$ is the ensemble standard deviation. On locomotion and in-hand manipulation, \method{}-Opt uses $\beta = 0.3$, $\recency = 120$, $\eps = 10^{-5}$, and an adaptive target $\ptarget_u$ that tracks the success bin with the largest recent progress. Nut threading uses a fixed target and the settings in \cref{app:impl_franka}. Because several settings differ from \method{}, the comparison is not a single-factor ablation of optimism.

\section{Shadow Evaluation Protocol}
\label{app:shadow}

\paragraph{Feedback streams.} Shared replay uses ordered episodes (\cref{tab:dirA}). For counts-only \method{}, we sample tasks with replacement in proportion to attempts $n_i$, draw Bernoulli labels with mean $s_i/n_i$ for $s_i$ successes, and use task descriptors and uniform loss weights ($20$ batches of $50{,}000$ events).

\paragraph{Ground truth.} We sample $M=1{,}024$ configurations per frozen stochastic policy, stratifying by history and, for nut threading or in-hand, tier or family. Let $\bar y_i$ average $K=16$ rollouts and let $S_h$ denote the sample from stratum $h$ of size $N_h$. The estimator
\begin{equation}
  \widehat{\mathrm{SE}} = \sum_h \frac{N_h}{\nTasks |S_h|}\sum_{i\in S_h} \Bigl[ (\hat{p}_i - \bar{y}_i)^2 - \frac{\bar{y}_i (1 - \bar{y}_i)}{K - 1} \Bigr],
\end{equation}
corrects squared error for rollout variance. Thresholds use $\bar y_i$. ECE uses ten bins. Rollout AUROC assigns positive and negative weights $w_i\bar y_i$ and $w_i(1-\bar y_i)$, with $w_i=N_h/(\nTasks |S_h|)$ and half credit for ties.

\paragraph{Scale.} The $39$ endpoints in \cref{tab:crossbench_full} and six earlier quadruped \method{} checkpoints ($1$k and $2.5$k for each of three seeds) yield $45\times1{,}024\times16=737{,}280$ rollouts. Replays reuse the same labels.

\FloatBarrier
\section{Additional Results}
\label{app:results}

This section reports per-terrain results on quadruped locomotion (\cref{tab:terrains}), per-family results on dexterous in-hand manipulation (\cref{tab:dex_family}), and multi-scale results across all completed runs on nut threading (\cref{tab:franka_full}).

\begin{table}[!htb]
  \caption{Per-terrain held-out success (\%) on quadruped locomotion after $5{,}000$ updates (mean over four seeds).}
  \label{tab:terrains}
  \vskip 0.05in
  \centering
  \small
  \setlength{\tabcolsep}{4pt}
  \begin{tabular}{lcccccccc}
    \toprule
    Terrain & Uniform & PLR & SGS-def. & SGS & Grid & $k$NN & \method{}-Opt & \method{} \\
    \midrule
    Gap & 87.0 & 88.0 & 92.7 & 97.3 & 90.5 & 87.0 & 95.9 & \textbf{98.3} \\
    Pit & 82.2 & 76.4 & 87.3 & 88.6 & \textbf{90.8} & 88.9 & 89.5 & 89.7 \\
    Radial beam & 41.6 & 35.5 & 57.8 & 42.3 & 24.4 & 34.2 & 87.8 & \textbf{89.8} \\
    Stairs & 96.9 & 90.0 & 97.0 & \textbf{99.1} & 95.8 & 97.7 & 97.0 & 97.0 \\
    Parallel box & 49.1 & 52.7 & 49.7 & 55.8 & 52.7 & 47.8 & 66.4 & \textbf{70.6} \\
    Balance beam & 38.6 & 31.7 & 57.0 & 37.7 & 24.8 & 30.3 & 85.3 & \textbf{90.0} \\
    Stepping stones & 13.8 & 23.6 & 14.5 & 13.8 & 16.3 & 15.2 & 26.4 & \textbf{27.8} \\
    Jump box & 28.1 & 43.4 & 31.7 & 27.0 & 32.8 & 29.8 & 51.9 & \textbf{56.1} \\
    Maze & 25.8 & 19.5 & 34.4 & \textbf{53.4} & 40.0 & 38.0 & 32.7 & 32.2 \\
    Contour & 84.1 & 79.7 & 82.7 & \textbf{91.6} & 87.3 & 85.0 & 86.7 & 87.7 \\
    Islands & 17.8 & 21.1 & 23.3 & 23.9 & 14.2 & 16.6 & 46.6 & \textbf{46.9} \\
    Climb box & 84.1 & 83.3 & 87.8 & \textbf{92.7} & 89.1 & 87.2 & 90.3 & 91.6 \\
    Inverted slope & \textbf{100.0} & 99.8 & \textbf{100.0} & 99.8 & \textbf{100.0} & \textbf{100.0} & \textbf{100.0} & \textbf{100.0} \\
    \midrule
    All & 57.6 & 57.3 & 62.8 & 63.3 & 58.4 & 58.3 & 73.6 & \textbf{75.2} \\
    \bottomrule
  \end{tabular}
\end{table}

\begin{table}[!htb]
  \caption{Per-family held-out success (\%) on dexterous in-hand manipulation after $10{,}000$ updates (mean $\pm$ s.d. over three seeds).}
  \label{tab:dex_family}
  \vskip 0.05in
  \centering
  \small
  \begin{tabular}{lccccc}
    \toprule
    Method & Axial roll & Fingertip lift & Poly reorient & In-hand translate & Planar spin \\
    \midrule
    Uniform & $85.9 \pm 3.5$ & $36.6 \pm 1.1$ & $45.9 \pm 0.8$ & $7.5 \pm 2.1$ & $\mathbf{19.0 \pm 21.8}$ \\
    PLR & $81.6 \pm 0.8$ & $36.8 \pm 0.4$ & $37.5 \pm 0.5$ & $9.6 \pm 1.3$ & $18.2 \pm 12.0$ \\
    SGS-default & $76.1 \pm 23.5$ & $39.1 \pm 1.8$ & $45.5 \pm 2.7$ & $7.9 \pm 0.9$ & $5.1 \pm 3.0$ \\
    SGS & $82.9 \pm 14.0$ & $41.0 \pm 2.1$ & $49.1 \pm 3.3$ & $8.9 \pm 1.1$ & $5.1 \pm 2.7$ \\
    Grid-SGS & $85.5 \pm 6.1$ & $41.0 \pm 1.7$ & $49.3 \pm 0.9$ & $7.6 \pm 1.4$ & $2.1 \pm 2.7$ \\
    $k$NN-SGS & $\mathbf{92.2 \pm 1.9}$ & $49.3 \pm 2.2$ & $52.6 \pm 0.5$ & $7.1 \pm 0.8$ & $5.5 \pm 1.5$ \\
    \method{}-Opt & $69.8 \pm 24.8$ & $63.1 \pm 1.6$ & $58.4 \pm 0.6$ & $\mathbf{12.7 \pm 2.3}$ & $0.2 \pm 0.1$ \\
    \method{} & $86.4 \pm 5.6$ & $\mathbf{67.7 \pm 3.3}$ & $\mathbf{61.8 \pm 1.8}$ & $12.2 \pm 1.0$ & $0.7 \pm 0.1$ \\
    \bottomrule
  \end{tabular}
\end{table}

\begin{table}[!htb]
  \caption{Nut threading: deterministic held-out success (\%) by initial-state tier at $5{,}000$ updates (left) and overall at $6{,}000$ updates (right), mean $\pm$ s.d.\ over three seeds (all $60$ runs completed at both budgets).}
  \label{tab:franka_full}
  \vskip 0.05in
  \centering
  \small
  \setlength{\tabcolsep}{4.5pt}
  \begin{tabular}{llccccc}
    \toprule
    & & \multicolumn{4}{c}{$5{,}000$ updates} & $6{,}000$ updates \\
    \cmidrule(lr){3-6} \cmidrule(lr){7-7}
    Pool & Method & Overall & Engaged & Near-mouth & Free-space & Overall \\
    \midrule
    \multirow{6}{*}{$32$K}
      & \textbf{\method{}} & $\mathbf{35.91 \pm 4.80}$ & 93.75 & 11.83 & 2.14 & $\mathbf{44.60 \pm 11.41}$ \\
      & Grid-SGS & $34.75 \pm 16.63$ & 73.35 & 26.71 & 4.20 & $40.36 \pm 17.64$ \\
      & SGS & $34.34 \pm 12.13$ & 80.96 & 19.01 & 3.04 & $42.20 \pm 14.65$ \\
      & \method{}-Opt & $24.20 \pm 5.69$ & 63.17 & 8.39 & 1.04 & $28.83 \pm 9.87$ \\
      & $k$NN-SGS & $9.50 \pm 3.30$ & 28.41 & 0.09 & 0.00 & $12.04 \pm 5.04$ \\
      & Uniform & $4.99 \pm 7.75$ & 14.06 & 0.67 & 0.23 & $5.72 \pm 8.15$ \\
    \midrule
    \multirow{6}{*}{$1$M}
      & \textbf{\method{}} & $\mathbf{46.55 \pm 24.70}$ & 88.08 & 28.33 & 23.23 & $\mathbf{53.40 \pm 29.73}$ \\
      & \method{}-Opt & $39.64 \pm 6.14$ & 93.84 & 23.26 & 1.82 & $52.39 \pm 15.49$ \\
      & Grid-SGS & $35.54 \pm 3.61$ & 96.09 & 8.68 & 1.85 & $40.26 \pm 6.84$ \\
      & SGS & $29.29 \pm 2.17$ & 80.21 & 7.09 & 0.58 & $33.12 \pm 1.95$ \\
      & $k$NN-SGS & $20.97 \pm 9.67$ & 56.31 & 5.93 & 0.67 & $23.72 \pm 9.18$ \\
      & Uniform & $1.83 \pm 1.82$ & 5.50 & 0.00 & 0.00 & $1.11 \pm 1.14$ \\
    \midrule
    \multirow{8}{*}{$4$M}
      & \textbf{\method{}} & $\mathbf{54.60 \pm 12.26}$ & 91.17 & 48.99 & 23.64 & $\mathbf{63.07 \pm 13.84}$ \\
      & \method{}-Opt & $43.48 \pm 13.02$ & 88.28 & 29.48 & 12.67 & $50.99 \pm 17.03$ \\
      & Grid-SGS & $31.06 \pm 6.89$ & 84.06 & 7.41 & 1.71 & $35.81 \pm 3.56$ \\
      & $k$NN-SGS & $21.06 \pm 12.96$ & 51.07 & 9.98 & 2.14 & $26.39 \pm 14.77$ \\
      & PLR & $9.82 \pm 4.20$ & 28.82 & 0.61 & 0.03 & $12.31 \pm 4.80$ \\
      & Uniform & $3.27 \pm 0.78$ & 9.81 & 0.00 & 0.00 & $3.71 \pm 3.16$ \\
      & SGS & $1.99 \pm 1.87$ & 5.96 & 0.00 & 0.00 & $2.17 \pm 2.82$ \\
      & SGS-default & $0.68 \pm 1.02$ & 2.05 & 0.00 & 0.00 & $0.71 \pm 0.77$ \\
    \bottomrule
  \end{tabular}
\end{table}

\begin{table}[!htb]
  \caption{Feedback density. Nut visit and feedback means use $5$k unless marked (effective feedback: last $10^6$ events, $200$-update half-life). Other columns use available snapshots ($4.9$k--$6$k for nut \method{}).}
  \label{tab:density}
  \vskip 0.05in
  \centering
  \small
  \setlength{\tabcolsep}{4pt}
  \begin{tabular}{llcccccc}
    \toprule
    Pool ($N$) & Method & Ever visited & Never visited & Visits (mean / med) & Last 500u cov. & Eff.\ fb.\ mean & Eff.\ fb.\ $\ge 1$ \\
    \midrule
    Nut $32$K & \method{} & $99.7\%$ & $0.3\%$ & $212.2 / 19.7$ & $57.9\%$ & $13.39$ & $50.5\%$ \\
    Nut $32$K & SGS & $100.0\%$ & $0.0\%$ & $239.9 / 13.3$ & --- & --- & --- \\
    Loco $104$K & \method{} & $95.4\%$ & $4.6\%$ & $15.5 / 12.2$ & $69.8\%$ (1k) & --- & --- \\
    Loco $104$K & SGS & $100.0\%$ & $0.0\%$ & $18.5 / 1.0$ & $15.0\%$ (1k) & --- & --- \\
    Nut $1$M & \method{} & $66.1\%$ & $33.9\%$ & $5.93 / 1.7$ & $34.6\%$ & $0.370$ & $12.4\%$ \\
    Nut $1$M & SGS & $100.0\%$ & $0.0\%$ & $6.06 / 1.0$ & --- & --- & --- \\
    Nut $4$M & \method{} & $50.9\%$ & $49.1\%$ & $1.40 / 0.3$ & $13.6\%$ & $0.085$ & $1.1\%$ \\
    Nut $4$M & SGS ($u=6$k) & $79.1\%$ & $20.9\%$ & $0.79 / 1.0$ & --- & --- & --- \\
    \bottomrule
  \end{tabular}
\end{table}

\FloatBarrier
\section{Cross-Benchmark Competence-Map Audit}
\label{app:crossbench}

\Cref{tab:crossbench_full,tab:dirA,tab:dirB} report own-run, shared-stream, and SGS-feedback audits (\cref{app:shadow}). On the $4$M SGS stream at $6$k, mean SE falls from $0.0608$ to $0.0071$ with counts-only \method{} (rollout AUROC $0.943$).

\begin{table}[!htb]
  \caption{Own-run audit (mean over three seeds; quadruped at $5{,}000$ updates, nut threading at $6{,}000$, in-hand at $10{,}000$). Mean $p_u$ estimates stochastic policy success on the training pool; bias is the mean of $\hat{p} - p_u$; false lock-in is the share of the pool with $\hat{p} < 0.05$ and $p_u \ge 0.5$ (\%).}
  \label{tab:crossbench_full}
  \vskip 0.05in
  \centering
  \small
  \begin{tabular}{llccccccc}
    \toprule
    Unit & Estimator & Mean $p_u$ & SE & ECE & AUROC & Bias & $\hat{p} < 0.05$ & False lock-in \\
    \midrule
    Quadruped $104$K & \method{} & $78.3$ & \textbf{0.0051} & \textbf{0.013} & \textbf{0.968} & $-0.006$ & $7.4$ & $\mathbf{0.04}$ \\
      & SGS & $66.9$ & 0.3051 & 0.341 & 0.739 & $-0.341$ & $66.2$ & $34.4$ \\
    \midrule
    Nut $32$K & \method{} & $42.7$ & \textbf{0.0058} & \textbf{0.008} & \textbf{0.952} & $-0.003$ & $39.5$ & $\mathbf{0.06}$ \\
      & SGS & $40.2$ & 0.1045 & 0.156 & 0.800 & $-0.148$ & $71.8$ & $14.8$ \\
    \midrule
    Nut $1$M & \method{} & $52.1$ & \textbf{0.0054} & 0.012 & 0.923 & $-0.008$ & $33.5$ & $0.01$ \\
      & \method{}-Opt & $49.9$ & 0.0080 & \textbf{0.010} & $0.944$ & $-0.006$ & $29.1$ & $0.06$ \\
      & $k$NN-SGS & $22.5$ & 0.0364 & 0.108 & \textbf{0.946} & $+0.093$ & $0.1$ & $\mathbf{0.00}$ \\
      & Grid-SGS & $39.2$ & 0.1264 & 0.167 & 0.791 & $-0.162$ & $75.7$ & $16.0$ \\
      & SGS & $31.9$ & 0.2184 & 0.264 & 0.587 & $-0.263$ & $93.8$ & $27.75$ \\
    \midrule
    Nut $4$M & \method{} & $60.3$ & \textbf{0.0063} & \textbf{0.009} & \textbf{0.918} & $-0.008$ & $17.2$ & $0.04$ \\
      & SGS & $1.7$ & 0.0608 & 0.116 & 0.583 & $+0.097$ & $78.2$ & $0.85$ \\
    \midrule
    Hand $1$M & \method{} & $50.75$ & \textbf{0.01045} & \textbf{0.014} & \textbf{0.968} & $+0.008$ & $33.5$ & $\mathbf{0.04}$ \\
      & SGS & $44.8$ & 0.1226 & 0.1785 & 0.805 & $-0.1175$ & $63.7$ & $13.8$ \\
    \bottomrule
  \end{tabular}
\end{table}

\begin{table}[!htb]
  \caption{Shared \method{} stream (Direction A). Frozen: online model. Replay: full history for quadruped (three milestones), last $10^6$ episodes for nut threading and in-hand (final checkpoint, neural refresh every $25$ updates and at the end). Bottom: never-visited configurations.}
  \label{tab:dirA}
  \vskip 0.05in
  \centering
  \small
  \begin{tabular}{lcccccccc}
    \toprule
    Unit & \method{} (frozen) & \method{} (replay) & w/o recency & $k$NN-SGS & Grid-SGS & SGS + Beta & SGS \\
    \midrule
    Quadruped $104$K & -- & \textbf{0.0082} & 0.0196 & 0.0716 & 0.0521 & 0.0844 & 0.0711 \\
    Nut $32$K & 0.0058 & \textbf{0.0165} & \textbf{0.0165} & 0.2017 & 0.0886 & 0.0966 & 0.0892 \\
    Nut $1$M & 0.0054 & 0.0133 & \textbf{0.0119} & 0.1680 & 0.1174 & 0.1520 & 0.1586 \\
    Nut $4$M & 0.0063 & 0.0158 & \textbf{0.0126} & 0.0862 & 0.0987 & 0.1468 & 0.1618 \\
    Hand $1$M & 0.01045 & 0.0140 & \textbf{0.0132} & 0.0649 & 0.1377 & 0.1516 & 0.1487 \\
    \midrule
    \multicolumn{8}{l}{\emph{Never-visited configurations}} \\
    Quadruped $104$K & -- & \textbf{0.0064} & 0.0078 & 0.1713 & 0.1004 & 0.2303 & 0.2303 \\
    Nut $32$K & 0.0027 & \textbf{0.0121} & -- & 0.397 & 0.240 & -- & 0.240 \\
    Nut $1$M & 0.0061 & \textbf{0.0196} & -- & 0.263 & 0.180 & -- & 0.174 \\
    Nut $4$M & 0.0073 & \textbf{0.0247} & -- & 0.159 & 0.155 & -- & 0.162 \\
    Hand $1$M & 0.0027 & \textbf{0.0053} & -- & 0.083 & 0.217 & -- & 0.234 \\
    \bottomrule
  \end{tabular}
\end{table}

\begin{table}[!htb]
  \caption{SGS feedback (Direction B). \method{} uses resampled counts without timestamps. Other quadruped estimators use chronological replay. Locked: early failures unvisited for $4$k updates on quadruped (EF4K), zero SGS estimates elsewhere. All three nut-threading pools use $6$k for all three seeds.}
  \label{tab:dirB}
  \vskip 0.05in
  \centering
  \small
  \begin{tabular}{llcccccc}
    \toprule
    Unit & Metric & SGS & SGS + Beta & Grid-SGS & $k$NN-SGS & \method{} & \method{}-Opt \\
    \midrule
    Quadruped $104$K & SE & 0.3052 & 0.1723 & 0.0971 & 0.1421 & 0.0575 & \textbf{0.0379} \\
      & AUROC (locked) & 0.500 & 0.508 & 0.843 & 0.869 & 0.923 & \textbf{0.947} \\
    Nut $32$K & SE & 0.1045 & 0.0883 & 0.0987 & 0.1314 & \textbf{0.0259} & 0.0261 \\
      & AUROC (locked) & 0.500 & 0.563 & 0.577 & 0.804 & \textbf{0.914} & \textbf{0.914} \\
      & False lock-in (\%) & 14.85 & 1.21 & 8.04 & \textbf{0.00} & 0.30 & 0.29 \\
    Nut $1$M & SE & 0.2184 & 0.1449 & 0.1370 & 0.0754 & 0.0248 & \textbf{0.0244} \\
      & AUROC (locked) & 0.500 & 0.559 & 0.790 & 0.922 & \textbf{0.962} & \textbf{0.962} \\
      & False lock-in (\%) & 27.75 & \textbf{0.00} & 3.99 & \textbf{0.00} & 0.28 & 0.32 \\
    Nut $4$M & SE & 0.0608 & 0.1380 & 0.0589 & 0.0093 & 0.0071 & \textbf{0.0070} \\
      & AUROC (locked) & 0.500 & 0.502 & 0.595 & 0.763 & \textbf{0.943} & 0.942 \\
    Hand $1$M & SE & 0.1226 & 0.1007 & 0.1438 & 0.0458 & \textbf{0.0358} & \textbf{0.0358} \\
      & AUROC (locked) & 0.500 & 0.598 & 0.566 & 0.907 & \textbf{0.938} & \textbf{0.938} \\
      & False lock-in (\%) & 13.81 & \textbf{0.00} & 6.83 & \textbf{0.00} & 0.05 & 0.05 \\
    \bottomrule
  \end{tabular}
\end{table}

\FloatBarrier
\section{Mechanism Analyses}
\label{app:mechanism}

\begin{figure*}[!htb]
  \centering
  \includegraphics[width=\textwidth]{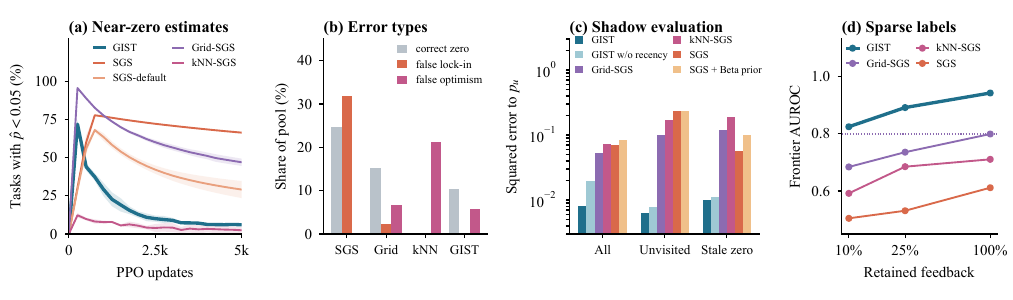}
  \vskip -0.08in
  \caption{\textbf{Diagnosing the competence map (quadruped locomotion).} \textbf{(a)} Share of the $104$K pool with $\hat{p}_u < 0.05$ over training (four seeds). \textbf{(b)} Error-type decomposition against frozen-policy ground truth on the SGS stream ($u=5{,}000$, three seeds): correct zeros ($\hat{p}<0.05, p_u<0.1$), false lock-in ($L_{\mathrm{false}}$: early failures unvisited $\ge 4$k updates with $\hat{p}<0.05, p_u\ge 0.5$), and false optimism ($\hat{p}\ge 0.3, p_u<0.05$). \textbf{(c)} Shadow-evaluation squared error on the shared \method{} stream (log scale). \textbf{(d)} Frontier-identification AUROC under label subsampling; dotted line: best non-neural estimator at $100\%$.}
  \label{fig:anymal_mech}
  \vskip -0.08in
\end{figure*}

This section collects the quadruped-specific analyses: the error-type decomposition, shadow evaluation, and label-sparsity results in \cref{fig:anymal_mech} and \cref{tab:estimation}, followed by the lock-in, prequential, and sparsity tables.

\begin{table}[!htb]
  \caption{\textbf{Shadow evaluation} on quadruped locomotion. Left: shared \method{} stream (three milestones $\times$ three seeds). Right: SGS stream and final SGS policy (three seeds); ``locked'': early failures unvisited during the last $4{,}000$ updates. SE: squared error to $p_u$.}
  \label{tab:estimation}
  \vskip 0.04in
  \centering
  \small
  \setlength{\tabcolsep}{3.0pt}
  
  \begin{tabular}{lccccc}
    \toprule
    & \multicolumn{3}{c}{\method{} stream} & \multicolumn{2}{c}{SGS stream} \\
    \cmidrule(lr){2-4} \cmidrule(lr){5-6}
    Estimator & SE & SE$_{\mathrm{unvis}}$ & ECE & SE & AUROC$_{\mathrm{locked}}$ \\
    \midrule
    SGS                       & .0711 & .2303 & .145 & .3052 & .500 \\
    SGS + Beta prior          & .0844 & .2303 & .184 & .1723 & .508 \\
    SGS + Beta + recency      & .1852 & .2303 & .216 & .1931 & .500 \\
    Grid-SGS                  & .0521 & .1004 & .048 & .0971 & .843 \\
    $k$NN-SGS                 & .0716 & .1713 & .122 & .1421 & .869 \\
    \method{} w/o recency     & .0196 & .0078 & .066 & \textbf{.0233} & \textbf{.953} \\
    \textbf{\method{}}        & \textbf{.0082} & \textbf{.0064} & \textbf{.013} & .0394 & .947 \\
    \bottomrule
  \end{tabular}
  \vskip -0.08in
\end{table}

\begin{table}[!htb]
  \caption{Stale-zero lock-in on quadruped locomotion at $u = 5{,}000$ (mean $\pm$ s.d. over four seeds; all columns are percentages except staleness, which is in updates). The early-failure cohort contains configurations with at least one completed episode and no success by $u = 1{,}000$; recovery counts a success before the end of training.}
  \label{tab:stale_zero}
  \vskip 0.05in
  \centering
  \small
  \setlength{\tabcolsep}{4pt}
  \begin{tabular}{lccccccc}
    \toprule
    Method & Never visited & $\hat{p} = 0$ & $\hat{p} < 0.05$ & Staleness of low est. & ESS$/N$ & Cohort revisited & Cohort recovered \\
    \midrule
    SGS & $0.0$ & $66.5 \pm 0.7$ & $66.5 \pm 0.7$ & $4{,}089 \pm 28$ & $6.5 \pm 0.3$ & $29.8 \pm 0.1$ & $13.8 \pm 0.7$ \\
    SGS-default & $0.0$ & $29.1 \pm 5.6$ & $29.2 \pm 5.6$ & $783 \pm 119$ & $65.2 \pm 2.5$ & $99.6 \pm 0.2$ & $54.6 \pm 6.9$ \\
    Grid-SGS & $37.4 \pm 2.0$ & $46.5 \pm 2.4$ & $47.1 \pm 2.4$ & $4{,}083 \pm 44$ & $20.0 \pm 1.2$ & $43.0 \pm 0.7$ & $35.5 \pm 1.7$ \\
    $k$NN-SGS & $1.3 \pm 0.9$ & $0.0$ & $2.4 \pm 2.1$ & $1{,}337 \pm 323$ & $74.6 \pm 3.9$ & $98.2 \pm 1.1$ & $54.2 \pm 7.0$ \\
    \method{}-Opt & $2.3 \pm 0.0$ & $0.0$ & $7.0 \pm 0.4$ & $1{,}152 \pm 66$ & $37.7 \pm 3.8$ & $96.7 \pm 0.1$ & $79.0 \pm 1.4$ \\
    \method{} & $4.6 \pm 0.2$ & $0.0$ & $6.1 \pm 0.3$ & $2{,}162 \pm 112$ & $44.0 \pm 0.6$ & $93.7 \pm 0.1$ & $78.2 \pm 0.2$ \\
    \bottomrule
  \end{tabular}
\end{table}

\paragraph{Locked tasks under the final SGS policy.} \Cref{tab:tabular_shadow} uses $16$ rollouts per configuration on $1{,}024$ stratified configurations per seed at $5$k. Separately, full-pool counts across four seeds show that $46.9\%$ of the SGS pool failed on a single visit by update $1{,}000$ and were never revisited. The full early-failure group without revisits accounts for $54.2\%$. Under SGS-default, $28.1\%$ had only failures and were last visited after update $2{,}000$. Under Grid-SGS, $36.5\%$ were unvisited configurations inheriting zero estimates from visited cells.

\begin{table}[!htb]
  \caption{False lock-in vs.\ false optimism against frozen-policy ground truth on quadruped locomotion ($u = 5{,}000$, three seeds, Horvitz--Thompson pool weighting). $L_{\mathrm{false}}$: early failures unvisited $\ge 4{,}000$ updates with $\hat{p} < 0.05$ and $p_u \ge 0.5$. False optimism: $\hat{p} \ge 0.30$ when $p_u < 0.05$.}
  \label{tab:false_lockin}
  \vskip 0.05in
  \centering
  \small
  \setlength{\tabcolsep}{4pt}
  \begin{tabular}{llccccc}
    \toprule
    Stream & Estimator & Raw $\hat{p} < 0.05$ & True zero ($p_u < 0.1$) & $L_{\mathrm{false}}$ & False optimism & $\mathbb{E}[p_u \mid \hat{p} < 0.05]$ \\
    \midrule
    \multirow{6}{*}{SGS stream}
      & SGS & $66.21\%$ & $24.74\%$ & $\mathbf{31.83\%}$ & $0.00\%$ & $51.19\%$ \\
      & SGS + Beta(1,1) & $0.00\%$ & $0.00\%$ & $0.00\%$ & $12.61\%$ & --- \\
      & Grid-SGS & $20.79\%$ & $15.17\%$ & $2.20\%$ & $6.70\%$ & $14.36\%$ \\
      & $k$NN-SGS & $0.00\%$ & $0.00\%$ & $0.00\%$ & $\mathbf{21.16\%}$ & --- \\
      & \method{} & $10.46\%$ & $10.32\%$ & $\mathbf{0.00\%}$ & $5.81\%$ & $0.42\%$ \\
      & \method{} w/o recency & $15.78\%$ & $14.83\%$ & $0.00\%$ & $2.46\%$ & $1.46\%$ \\
    \midrule
    \multirow{4}{*}{\method{} stream}
      & SGS & $9.57\%$ & $6.77\%$ & $0.27\%$ & $4.37\%$ & $10.08\%$ \\
      & Grid-SGS & $3.67\%$ & $3.47\%$ & $0.00\%$ & $4.96\%$ & $1.52\%$ \\
      & $k$NN-SGS & $0.00\%$ & $0.00\%$ & $0.00\%$ & $\mathbf{7.71\%}$ & --- \\
      & \method{} (replay / online) & $6.75\% / 7.36\%$ & $6.44\% / 6.96\%$ & $0.00\% / 0.04\%$ & $\mathbf{0.00\%}$ & $1.09\% / 1.56\%$ \\
    \bottomrule
  \end{tabular}
\end{table}

\begin{table}[!htb]
  \caption{Final SGS policy on locomotion (mean $\pm$ sample s.d.\ across three seeds, medians averaged across seeds). Share and threshold columns are percentages. EF4K denotes early failures without revisits for $4{,}000$ updates. Recent positives had at least one success by $5$k and a visit after $4$k.}
  \label{tab:tabular_shadow}
  \vskip 0.05in
  \centering
  \small
  \begin{tabular}{lcccccc}
    \toprule
    Subset & Share of pool & Mean $p_u$ & Median $p_u$ & $p_u = 0$ & $p_u \ge 0.5$ & $p_u \ge 0.8$ \\
    \midrule
    Full pool & $100.0$ & $0.669 \pm 0.018$ & $0.979$ & $21.9 \pm 1.8$ & $67.9 \pm 1.3$ & $63.2 \pm 1.7$ \\
    EF4K & $54.1 \pm 0.5$ & $0.579 \pm 0.031$ & $0.833$ & $27.6 \pm 2.7$ & $58.9 \pm 2.3$ & $53.2 \pm 2.9$ \\
    All $\hat{p} = 0$ & $66.2 \pm 0.1$ & $0.512 \pm 0.028$ & $0.583$ & $33.0 \pm 2.8$ & $52.0 \pm 2.1$ & $45.8 \pm 2.5$ \\
    Recent positives & $13.0 \pm 0.3$ & $0.950 \pm 0.005$ & $1.000$ & $0.3 \pm 0.3$ & $97.5 \pm 0.7$ & $93.3 \pm 0.9$ \\
    \bottomrule
  \end{tabular}
\end{table}

\paragraph{Recency and coverage.} On the SGS stream (\cref{tab:estimation}, right), the unweighted neural estimator is better calibrated than \method{} (ECE $0.015$ versus $0.061$). At $5$k, SGS assigns nearly all sampling mass to the recent positives in \cref{tab:tabular_shadow}, which cover $13\%$ of the pool and have mean success $0.95$. With recency weighting, mean prediction bias is $+0.061$ over the full pool and $+0.071$ outside this subset. On the broader \method{} stream, recency weighting reduces calibration error by a factor of $4.9$. Its benefit thus depends on coverage.

\paragraph{Prequential evaluation.} We also evaluate each estimator on its own closed-loop run by predicting the outcomes of the next $250$ updates from a frozen snapshot (\cref{tab:prequential}). Because each estimator is scored on its own sampling distribution, this comparison is confounded: $k$NN-SGS samples a bimodal mix of very easy and very hard tasks, which are easy to predict, and attains the lowest Brier score, while \method{} concentrates sampling near the frontier, where outcomes are least predictable. The shadow evaluation removes this confound. Late in training, \method{} attains the lowest calibration error, and outcomes of configurations that SGS and Grid-SGS estimate below $0.05$ succeed $83.7\%$ and $74.9\%$ of the time.

\begin{table}[!htb]
  \caption{Prequential evaluation on each method's own run (four seeds). Brier and BSS over $u \in [250, 4{,}750]$; ECE for $u \ge 2{,}500$; last column: mean across seeds of realized success of episodes on configurations with $\hat{p} < 0.05$.}
  \label{tab:prequential}
  \vskip 0.05in
  \centering
  \small
  \begin{tabular}{lccccc}
    \toprule
    Estimator & Brier & BSS & Late ECE & Unvisited AUROC & Success when $\hat{p} < 0.05$ \\
    \midrule
    SGS & $0.173$ & $-0.713$ & $0.106$ & $0.500$ & $83.0\%$ \\
    SGS-default & $0.143$ & $+0.193$ & $0.135$ & $0.500$ & $26.5\%$ \\
    Grid-SGS & $0.213$ & $-0.227$ & $0.041$ & $0.472$ & $79.9\%$ \\
    $k$NN-SGS & $0.120$ & $+0.441$ & $0.049$ & $0.869$ & $8.2\%$ \\
    \method{}-Opt & $0.178$ & $+0.253$ & $0.018$ & $0.893$ & $22.6\%$ \\
    \method{} & $0.155$ & $+0.157$ & $0.015$ & $0.752$ & $53.9\%$ \\
    \bottomrule
  \end{tabular}
\end{table}

\begin{table}[!htb]
  \caption{Phase-stratified prequential realized success (\%) on $\hat{p} < 0.05$ configurations (quadruped locomotion, four seeds, pooled over episodes). For \method{}, $95.1\%$ of all successes in the pooled metric occur in the early non-stationary phase ($u \le 750$); by late training ($u \ge 2{,}500$), realized success drops to $4.2\%$ ($2.9\%$ in the final $1{,}500$ updates), versus $83.7\%$ for SGS.}
  \label{tab:preq_phase}
  \vskip 0.05in
  \centering
  \small
  \begin{tabular}{lcccc}
    \toprule
    Estimator & Pooled & Early ($u \le 750$) & Mid ($1\text{k}$--$2.25\text{k}$) & Late ($u \ge 2.5\text{k}$) \\
    \midrule
    SGS & $83.0\%$ & $77.4\%$ & $83.7\%$ & $83.7\%$ \\
    Grid-SGS & $80.0\%$ & $81.1\%$ & $80.9\%$ & $74.9\%$ \\
    SGS-default & $26.2\%$ & $36.9\%$ & $29.0\%$ & $17.0\%$ \\
    $k$NN-SGS & $8.0\%$ & $20.2\%$ & $1.4\%$ & $0.9\%$ \\
    \method{}-Opt & $22.6\%$ & $38.0\%$ & $10.3\%$ & $2.9\%$ \\
    \method{} & $54.1\%$ & $66.3\%$ & $15.3\%$ & $\mathbf{4.2\%}$ \\
    \bottomrule
  \end{tabular}
\end{table}

\begin{table}[!htb]
  \caption{CPU replay on the shared \method{} stream (three seeds $\times$ three milestones, two masks at $10\%$ and $25\%$, one at $100\%$). MSE uses $\bar y_i$ without variance correction. Unvisited is defined after masking. Frontier AUROC ranks $4\hat p(1-\hat p)$ for $\bar y_i\in[0.2,0.8]$. Top-$20\%$ uses sampling priority.}
  \label{tab:sparsity}
  \vskip 0.05in
  \centering
  \small
  \begin{tabular}{llccccc}
    \toprule
    Retention & Estimator & MSE & ECE & MSE (unvisited) & Frontier AUROC & Top-20\% precision \\
    \midrule
    \multirow{4}{*}{$100\%$} & \method{} & $\mathbf{0.0107}$ & $\mathbf{0.012}$ & $\mathbf{0.0078}$ & $\mathbf{0.942}$ & $\mathbf{0.381}$ \\
      & Grid-SGS & $0.0547$ & $0.048$ & $0.1016$ & $0.799$ & $0.244$ \\
      & $k$NN-SGS & $0.0742$ & $0.121$ & $0.1725$ & $0.710$ & $0.208$ \\
      & SGS & $0.0737$ & $0.140$ & $0.2315$ & $0.611$ & $0.114$ \\
    \midrule
    \multirow{4}{*}{$25\%$} & \method{} & $\mathbf{0.0192}$ & $\mathbf{0.017}$ & $\mathbf{0.0167}$ & $\mathbf{0.891}$ & $\mathbf{0.320}$ \\
      & Grid-SGS & $0.0708$ & $0.074$ & $0.0990$ & $0.735$ & $0.208$ \\
      & $k$NN-SGS & $0.0852$ & $0.134$ & $0.1348$ & $0.685$ & $0.191$ \\
      & SGS & $0.1295$ & $0.112$ & $0.2232$ & $0.531$ & $0.088$ \\
    \midrule
    \multirow{4}{*}{$10\%$} & \method{} & $\mathbf{0.0346}$ & $\mathbf{0.031}$ & $\mathbf{0.0324}$ & $\mathbf{0.824}$ & $\mathbf{0.268}$ \\
      & Grid-SGS & $0.0879$ & $0.090$ & $0.1063$ & $0.684$ & $0.182$ \\
      & $k$NN-SGS & $0.1120$ & $0.132$ & $0.1355$ & $0.592$ & $0.107$ \\
      & SGS & $0.1694$ & $0.119$ & $0.2191$ & $0.505$ & $0.077$ \\
    \bottomrule
  \end{tabular}
\end{table}

\clearpage
\section{Region-Level Lock-in and Estimator--Kernel Analysis}
\label{app:exploration}

\Cref{tab:starvation,tab:counterfactual} report the starvation survey and offline kernel analysis. Switching the stalled $1$M seed-$202$ run to the default kernel at update $4{,}800$ raises near-mouth success at $6$k from $0.17\%$ to $4.60\%$. Engaged success falls from $90.45\%$ to $87.15\%$, leaving a $0.34$-point overall gain (\cref{tab:phase_a}). From scratch, a $5\%$ uniform floor delays \method{} by about $1{,}000$ updates. The runs in \cref{tab:phase_b} stop near $3$k and address only early training.

\begin{table}[!htb]
  \caption{Starvation streak (longest run of $p(\mathrm{NM})<1\%$ over updates $500$--$5{,}000$), near-mouth (NM) success, engaged-tier change from peak to end ($\Delta E$), and entropy across all $18$ runs at $5$k. Spearman $\rho=-0.729$ for streak vs.\ NM success ($-0.929$ for \method{} alone).}
  \label{tab:starvation}
  \vskip 0.05in
  \centering
  \small
  \setlength{\tabcolsep}{4pt}
  \begin{tabular}{lllcccc}
    \toprule
    Pool & Method & Seed & Max $p(\text{NM}) < 1\%$ streak & NM @5k (\%) & $\Delta E$ (pp) & Policy entropy ($u1\text{k} \to u5\text{k}$) \\
    \midrule
    $4$M & \method{}-Opt & 101 & $613$ & $50.35$ & $+0.0$ & $-6.30 \to -6.22$ \\
    $4$M & \method{} & 202 & $993$ & $59.98$ & $-0.7$ & $-7.24 \to -9.70$ \\
    $32$K & \method{}-Opt & 202 & $1{,}086$ & $2.34$ & $+0.0$ & $-10.71 \to -11.16$ \\
    $32$K & \method{}-Opt & 101 & $1{,}181$ & $22.22$ & $-2.6$ & $-7.50 \to -8.69$ \\
    $1$M & \method{} & 43 & $1{,}397$ & $67.27$ & $+0.0$ & $-5.56 \to -7.34$ \\
    $4$M & \method{}-Opt & 43 & $1{,}441$ & $37.76$ & $+0.0$ & $-10.19 \to -6.26$ \\
    $4$M & \method{} & 101 & $2{,}042$ & $49.74$ & $-1.2$ & $-3.07 \to -6.32$ \\
    $1$M & \method{}-Opt & 43 & $2{,}083$ & $36.28$ & $-1.3$ & $-4.38 \to -3.39$ \\
    $1$M & \method{}-Opt & 101 & $2{,}163$ & $1.04$ & $+0.0$ & $-4.88 \to -10.02$ \\
    $1$M & \method{} & 101 & $2{,}242$ & $17.62$ & $-0.2$ & $-8.36 \to -8.21$ \\
    $4$M & \method{} & 43 & $2{,}489$ & $37.24$ & $+0.0$ & $-6.11 \to -6.75$ \\
    $32$K & \method{} & 43 & $2{,}696$ & $28.47$ & $-0.3$ & $-7.50 \to -5.71$ \\
    $1$M & \method{}-Opt & 202 & $2{,}757$ & $32.47$ & $-1.6$ & $-5.90 \to -5.04$ \\
    $32$K & \method{}-Opt & 43 & $3{,}261$ & $0.61$ & $+0.0$ & $-12.42 \to -6.05$ \\
    $32$K & \method{} & 101 & $3{,}700$ & $6.86$ & $-1.3$ & $-3.54 \to -7.99$ \\
    $4$M & \method{}-Opt & 202 & $4{,}357$ & $0.35$ & $+0.0$ & $-1.24 \to -10.38$ \\
    $1$M & \method{} & 202 & $4{,}501$ & $0.09$ & $+0.0$ & $-10.66 \to -9.61$ \\
    $32$K & \method{} & 202 & $4{,}501$ & $0.17$ & $+0.0$ & $-8.72 \to -8.81$ \\
    \bottomrule
  \end{tabular}
\end{table}

\begin{table}[!htb]
  \caption{Offline estimator $\times$ kernel counterfactual on quadruped locomotion shadow evaluations ($u = 5{,}000$, three seeds, Horvitz--Thompson pool weighting). TV: total variation distance to the oracle distribution using $p_u$ with the same kernel.}
  \label{tab:counterfactual}
  \vskip 0.05in
  \centering
  \small
  \setlength{\tabcolsep}{4pt}
  \begin{tabular}{lllcccc}
    \toprule
    Stream & Estimator & Kernel & Hard ($p_u < 0.1$) & Frontier ($0.2 \le p_u \le 0.8$) & Mastered ($p_u > 0.85$) & TV to oracle \\
    \midrule
    \multirow{7}{*}{\method{} stream}
      & SGS & Sharp & $9.78\%$ & $14.79\%$ & $69.63\%$ & $0.597$ \\
      & SGS & Default & $10.73\%$ & $16.25\%$ & $66.78\%$ & $0.370$ \\
      & Grid-SGS & Sharp & $11.82\%$ & $18.70\%$ & $61.66\%$ & $0.579$ \\
      & $k$NN-SGS & Sharp & $13.18\%$ & $13.98\%$ & $66.74\%$ & $0.666$ \\
      & \method{} & Sharp & $\mathbf{4.20\%}$ & $\mathbf{33.12\%}$ & $52.07\%$ & $0.369$ \\
      & \method{} & Default & $14.00\%$ & $19.29\%$ & $58.70\%$ & $0.279$ \\
      & \method{} & Sharp + $5\%$ floor & $4.61\%$ & $32.05\%$ & $53.01\%$ & $0.351$ \\
    \midrule
    \multirow{5}{*}{SGS stream}
      & SGS & Sharp & $0.70\%$ & $15.38\%$ & $75.18\%$ & $0.870$ \\
      & SGS & Default & $18.43\%$ & $9.46\%$ & $66.69\%$ & $0.437$ \\
      & \method{} & Sharp & $25.61\%$ & $\mathbf{23.43\%}$ & $39.01\%$ & $0.498$ \\
      & \method{} & Default & $29.92\%$ & $14.22\%$ & $47.72\%$ & $0.308$ \\
      & \method{} & Sharp + $5\%$ floor & $25.57\%$ & $22.70\%$ & $40.11\%$ & $0.473$ \\
    \bottomrule
  \end{tabular}
\end{table}

\begin{table}[!htb]
  \caption{Kernel intervention on the stalled $1$M seed-$202$ \method{} run ($u=4{,}800\to6{,}000$).}
  \label{tab:phase_a}
  \vskip 0.05in
  \centering
  \small
  \begin{tabular}{lcccc}
    \toprule
    Intervention & NM share (last $100$ updates) & Held-out overall @$6$k & Held-out NM @$6$k & Held-out E @$6$k \\
    \midrule
    Control (Sharp, $\eta = 0$) & $0.2\%$ & $30.24\%$ & $0.17\%$ & $90.45\%$ \\
    Sharp + $5\%$ floor ($\eta = 0.05$) & $2.5\%$ & $30.82\%$ & $0.78\%$ & $91.67\%$ \\
    Default kernel & $26.1\%$ & $30.58\%$ & $4.60\%$ & $87.15\%$ \\
    \bottomrule
  \end{tabular}
\end{table}

\clearpage
\begin{table}[!t]
  \caption{From-scratch kernel comparison on $1$M nut threading, stopped after about $3{,}000$ updates (online statistics over the last $100$ updates before stopping). A static uniform floor delays \method{}'s cold start by about $1{,}000$ updates relative to the main runs (near-mouth online success at $u = 3{,}000$: $2.2\%$ vs.\ $39.2\%$ for seed $43$; $0.9\%$ vs.\ $9.3\%$ for seed $101$); SGS with a floor concentrates on a small easy subset, and SGS with the default kernel remains in its cold start until stopping.}
  \label{tab:phase_b}
  \vskip 0.05in
  \centering
  \small
  \begin{tabular}{llcccc}
    \toprule
    Variant & Seed & Stopped at & Online success E / NM / FS (\%) & Effective sampled configs & Top-5K mass \\
    \midrule
    \multirow{3}{*}{\method{} + $5\%$ floor} & 43 & 3{,}236 & 74.9 / 1.7 / 0.1 & 356{,}944 & $2.5\%$ \\
      & 101 & 3{,}179 & 71.2 / 0.8 / 0.0 & 251{,}007 & $3.5\%$ \\
      & 202 & 2{,}256 & 71.8 / 0.4 / 0.0 & 285{,}451 & $3.2\%$ \\
    \midrule
    \multirow{3}{*}{SGS + $5\%$ floor} & 43 & 3{,}207 & 81.6 / 0.9 / 0.0 & 24{,}175 & $57.3\%$ \\
      & 101 & 3{,}294 & 83.4 / 0.7 / 0.0 & 25{,}981 & $49.2\%$ \\
      & 202 & 2{,}849 & 85.7 / 2.7 / 0.0 & 26{,}111 & $49.6\%$ \\
    \midrule
    \multirow{3}{*}{SGS-default} & 43 & 3{,}205 & 4.6 / 0.0 / 0.0 & near uniform & -- \\
      & 101 & 3{,}492 & 13.2 / 0.0 / 0.0 & near uniform & -- \\
      & 202 & 3{,}244 & 15.0 / 0.0 / 0.0 & near uniform & -- \\
    \bottomrule
  \end{tabular}
\end{table}

\section{Ablations and Computational Cost}
\label{app:ablations}

\Cref{tab:recency,tab:components} report the closed-loop recency and component ablations on quadruped locomotion, and \cref{tab:cost} summarizes measured in-training sampling overhead and state memory across pool sizes from $32$K to $4$M configurations.

\begin{table}[!htb]
  \caption{Closed-loop recency ablation on quadruped locomotion (three paired seeds): held-out success (\%) over training, held-out AUC (\%), and the number of the $16$ fixed strict routes passed (\cref{app:impl_anymal}).}
  \label{tab:recency}
  \vskip 0.05in
  \centering
  \small
  \begin{tabular}{lcccccccc}
    \toprule
    Variant & @500 & @1k & @2k & @3k & @4k & @5k & AUC & Strict \\
    \midrule
    \method{} ($\recency = 100$) & $30.8 \pm 0.7$ & $45.5 \pm 0.6$ & $61.9 \pm 1.7$ & $68.2 \pm 1.5$ & $71.3 \pm 0.7$ & $73.7 \pm 1.3$ & $62.2 \pm 0.8$ & $11.0$ \\
    w/o recency ($w = 1$) & $29.0 \pm 2.1$ & $42.6 \pm 1.3$ & $54.0 \pm 3.8$ & $61.2 \pm 5.6$ & $66.8 \pm 5.6$ & $70.1 \pm 4.3$ & $56.9 \pm 4.0$ & $9.0$ \\
    \bottomrule
  \end{tabular}
\end{table}

\begin{table}[!htb]
  \caption{Component ablations on quadruped locomotion (three paired seeds each, mean $\pm$ s.d.). Component variants were trained on L40S GPUs and are compared with a same-hardware \method{} control; the recency ablation and its control ran on L40 GPUs.}
  \label{tab:components}
  \vskip 0.05in
  \centering
  \small
  \begin{tabular}{llcccc}
    \toprule
    Variant & Hardware & Success @5k & $\Delta$ vs.\ control & Clean @5k & AUC \\
    \midrule
    \method{} (control) & L40 & $73.69 \pm 1.32$ & -- & $70.22 \pm 0.63$ & $62.24 \pm 0.76$ \\
    w/o recency ($w = 1$) & L40 & $70.08 \pm 4.35$ & $-3.61$ & $67.92 \pm 3.96$ & $56.95 \pm 4.00$ \\
    \midrule
    \method{} (control) & L40S & $71.89 \pm 3.05$ & -- & $67.18 \pm 7.57$ & $60.02 \pm 3.10$ \\
    default kernel & L40S & $67.08 \pm 2.84$ & $-4.81$ & $65.02 \pm 2.53$ & $55.96 \pm 3.37$ \\
    w/o Fourier features & L40S & $70.48 \pm 0.60$ & $-1.41$ & $67.40 \pm 1.57$ & $59.79 \pm 0.87$ \\
    single member ($\nEns = 1$) & L40S & $73.83 \pm 3.39$ & $+1.94$ & $69.31 \pm 6.71$ & $61.17 \pm 3.61$ \\
    \bottomrule
  \end{tabular}
\end{table}

\begin{table}[!htb]
  \caption{Measured in-training sampling overhead (share of update time) and sampler state size. At $4$M, measurements cover three \method{} runs and one per other method. Overhead is a within-run fraction.}
  \label{tab:cost}
  \vskip 0.05in
  \centering
  \small
  \begin{tabular}{llcccc}
    \toprule
    Benchmark (pool) & Method & Update time (s) & Sampler overhead (ms) & Overhead & State (MiB) \\
    \midrule
    Nut threading ($32$K) & \method{} & $41.5$ & $155.9$ & $0.38\%$ & $27.1$ \\
    Locomotion ($104$K) & \method{} & $2.34$ & $31.5$ & $1.35\%$ & $56.0$ \\
    Nut threading ($1$M) & \method{} & $38.5$ & $312.7$ & $0.81\%$ & $145.2$ \\
    \midrule
    \multirow{5}{*}{Nut threading ($4$M)} & \method{} & $32.8$ & $741.0$ & $2.27\%$ & $511.4$ \\
      & Grid-SGS & $29.1$ & $99.4$ & $0.34\%$ & $212.8$ \\
      & $k$NN-SGS & $25.3$ & $2{,}119.9$ & $8.38\%$ & $749.2$ \\
      & SGS & $21.2$ & $85.9$ & $0.40\%$ & $541.7$ \\
      & Uniform & $24.2$ & $33.0$ & $0.14\%$ & $76.3$ \\
    \bottomrule
  \end{tabular}
\end{table}

\end{document}